\documentclass{article} % For LaTeX2e
\usepackage{iclr2027_conference,times}

\usepackage{amsmath,amsfonts,bm}

\def\eqref#1{equation~\ref{#1}}
\def\1{\bm{1}}

\DeclareMathAlphabet{\mathsfit}{\encodingdefault}{\sfdefault}{m}{sl}
\SetMathAlphabet{\mathsfit}{bold}{\encodingdefault}{\sfdefault}{bx}{n}

\usepackage{hyperref}
\usepackage{url}

\usepackage[utf8]{inputenc} % allow utf-8 input
\usepackage[T1]{fontenc}    % use 8-bit T1 fonts
\usepackage{hyperref}       % hyperlinks
\usepackage{url}            % simple URL typesetting
\usepackage{booktabs}       % professional-quality tables
\usepackage{amsfonts}       % blackboard math symbols
\usepackage{nicefrac}       % compact symbols for 1/2, etc.
\usepackage{microtype}      % microtypography
\usepackage{xcolor}         % colors
\usepackage{multirow}
\usepackage[table]{xcolor}
\usepackage{graphicx}
\usepackage{booktabs}
\usepackage{amssymb}
\usepackage{amsmath}
\usepackage{float}
\usepackage{wrapfig}
\usepackage{caption}
\usepackage{pdflscape}
\usepackage{xcolor}

\title{\centering
PanoDPG: \textbf{D}ecoupled \textbf{P}ose and \textbf{G}eometry\\
Estimation for High-Resolution\\
Panoramic 3D Reconstruction}

\author{%
\parbox[t]{\dimexpr\textwidth-2\tabcolsep\relax}{%
  \centering
  \bfseries
  Jing OU$^{1}$ \quad
  Zidong Cao$^{1}$ \quad
  Liaoyuan Fan$^{2}$ \quad
  Shuai Zhang$^{1}$ \quad
  Mengrui Yin$^{3}$\\[3pt]
  Dongli Wu$^{1}$ \quad
  Zhuoxiao Li$^{1}$ \quad
  Tongyan Hua$^{1}$ \quad
  Haoang Li$^{1}$ \quad
  Wufan Zhao$^{1\dagger}$\\[7pt]
  \normalfont\small
  $^{1}$\,The Hong Kong University of Science and Technology (Guangzhou)\\[1pt]
  $^{2}$\,The University of Hong Kong \qquad
  $^{3}$\,Chengdu University of Information Technology\\[4pt]
  {\footnotesize $^{\dagger}$Corresponding author.}
}}

\iclrfinalcopy % Uncomment for camera-ready version, but NOT for submission.
\begin{document}

\maketitle

\providecommand{\bestresult}[1]{%
    \cellcolor[HTML]{FFCCC9}\textbf{#1}}
\providecommand{\secondresult}[1]{%
    \cellcolor[HTML]{FFCE93}#1}

\begin{figure}[!h]
    \centering
    \includegraphics[width=0.87\linewidth]{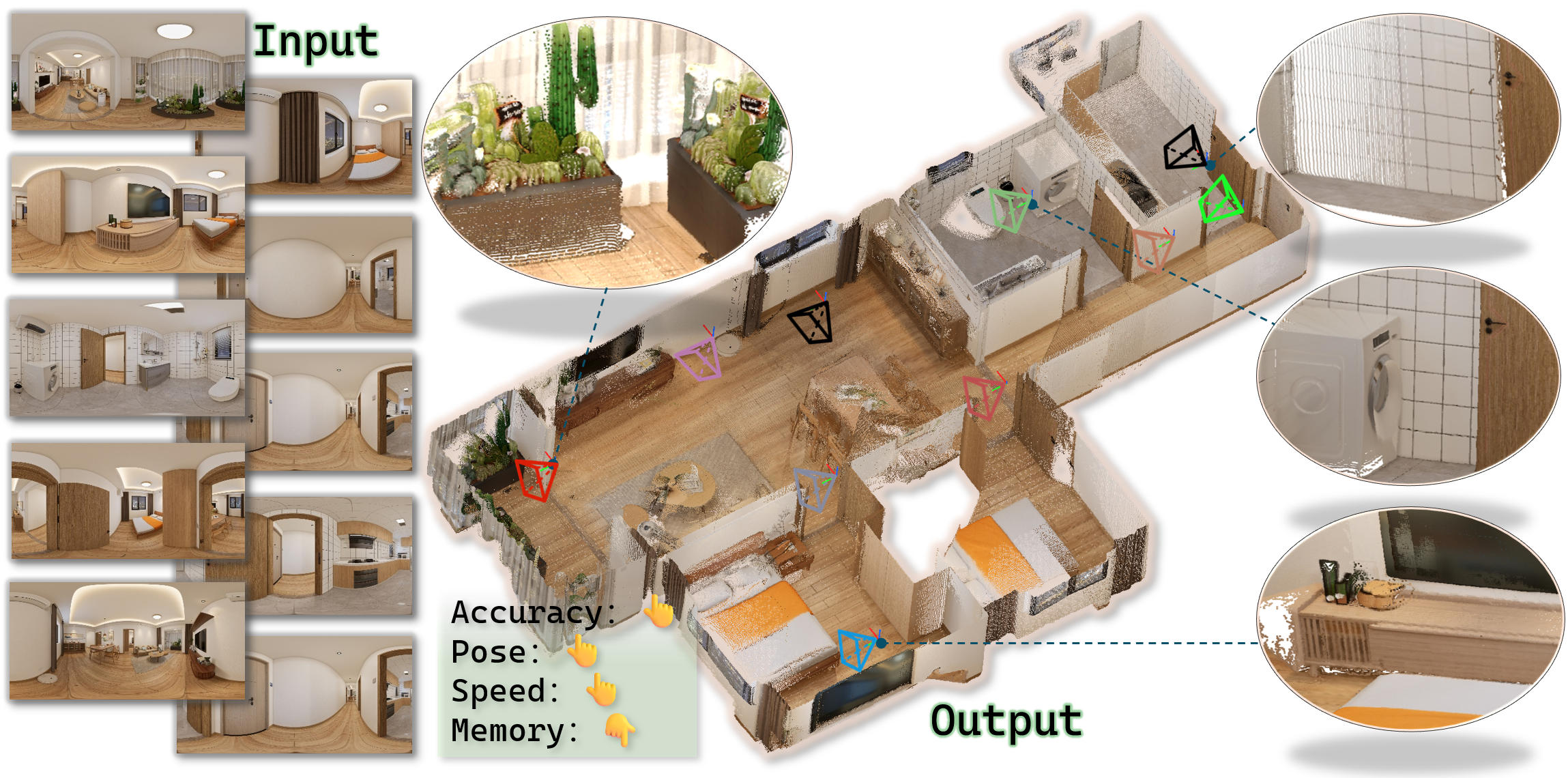}
    % \vspace{-15pt}
    \caption{{\textbf{PanoDPG} recovers coherent 3D scenes with fine geometric details and accurate camera poses from multi-view panoramas, while maintaining low computational and memory costs.}}

    \vspace{0pt}
    \label{fig:teaser}
\end{figure}

\begin{abstract}
Panoramic imagery captures $360^\circ$ scene context for applications such as
robotics and virtual reality. However, its wide field of view limits local
detail at low resolution, making high-resolution inputs important for
accurate, high-fidelity 3D reconstruction.
Feed-forward panoramic 3D reconstruction becomes computationally expensive
at high resolution, especially when pose estimation and dense geometry
reconstruction share global interactions. Our key observation is that
\textbf{Geometry benefits from higher resolution, while pose accuracy peaks at moderate resolutions.} This motivates task-specific
processing for pose and geometry. We propose PanoDPG, a dual-branch framework
that performs global camera reasoning on low-resolution equirectangular images
and detailed geometry reconstruction on high-resolution cubemap views. This
design preserves the broad panoramic context needed for pose estimation while
reducing spherical distortion and retaining fine-grained details for geometry
prediction. The two branches communicate through register tokens, which also
exchange context across cubemap groups without all-to-all interaction among
high-resolution tokens. Experiments on multiple datasets
show that PanoDPG achieves competitive or state-of-the-art reconstruction
accuracy with substantially reduced computational cost for high-resolution panoramic reconstruction.
\end{abstract} 
\section{Introduction}
\label{intro}
% \label{sec:method} 
% \begin{figure}[t]
%     \centering
%     \includegraphics[width=1\linewidth]{figures/framework.jpg}
%     \caption{Enter Caption}
%     \label{fig:placeholder}
% \end{figure}

Recovering poses and dense geometry from multi-view images is fundamental to robotic perception and digital mapping~\cite{cadena2016past,koestler2022tandem,li2026skyanchor}. Feed-forward methods, including VGGT~\cite{wang2025vggt}, $\pi^3$~\cite{wang2026pi}, Depth Anything 3~\cite{lin2025depth}, and VGGT-$\Omega$~\cite{wang2026vggt}, jointly predict poses and 3D structures using a single network. Panoramic imagery provides a $360^\circ$ field of view and scene context~\citep{ai2025survey,gao2022review}. PanoVGGT~\cite{guo2026panovggt}, Argus~\cite{li2026argus}, and Wid3R~\cite{jung2026wid3r} extend this paradigm to panoramic or wide-field imagery. However, distributing pixels over the surrounding scene reduces local angular sampling density under comparable pixel budgets, making high-resolution inputs important for recovering geometric details.

Existing joint reconstruction architectures share feature
representations and cross-frame interactions between pose
estimation and geometry prediction~\cite{wang2025vggt,wang2026vggt}.
% For $N$ views containing $L$ tokens each, dense global attention
% incurs a computational complexity of $\mathcal{O}((NL)^2)$.
Consequently, increasing the input resolution to recover finer
geometric details also increases the cost of global pose reasoning.
Such architectures couple the two tasks to
a common spatial resolution and image representation, raising
the question of whether these choices are equally suitable for
both tasks.

\begin{wrapfigure}{r}{0.3\textwidth}
    \centering
    \includegraphics[width=\linewidth]{
    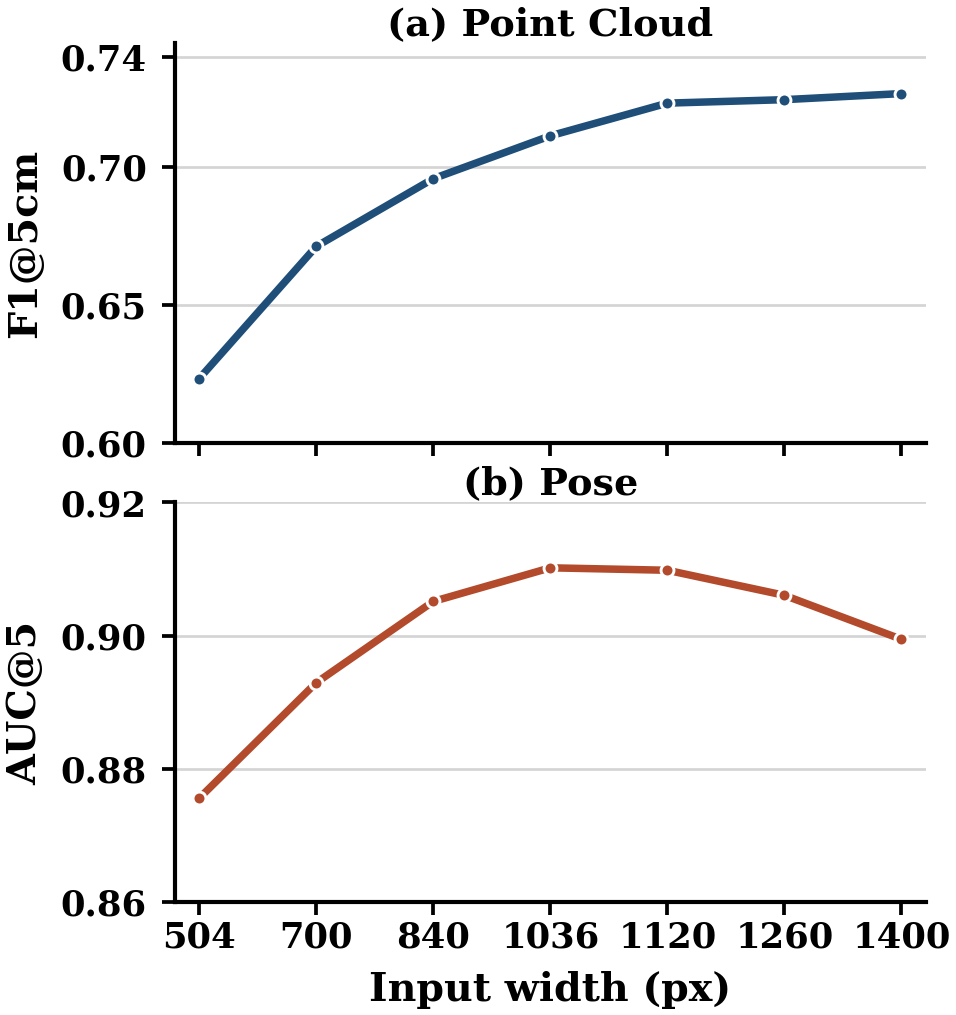}
    \caption{Resolution sensitivity of PanoVGGT on Holo360D.
    Point-cloud F1 consistently improves with increasing input
    resolution, whereas pose AUC@5 peaks at $1036 \times 518$.}
    \label{fig:intro}
    \vspace{-10pt}
\end{wrapfigure}

Our key insight is that \textbf{pose estimation and geometry
reconstruction benefit differently from spatial resolution
and image representation.}
In terms of resolution, pose estimation relies primarily on
scene-level context, whereas dense geometry reconstruction
requires fine-grained spatial features.
Our empirical study of PanoVGGT on Holo360D
(Fig.~\ref{fig:intro}, Appendix~\ref{app:empirical_analysis})
reveals that point-cloud F1 consistently improves with
increasing input resolution, while pose AUC@5 peaks at
$1036 \times 518$.
This observation suggests that finer geometric details can
be recovered without a corresponding increase in the
resolution used for pose estimation.

Beyond spatial resolution, the two tasks also favor different
panoramic representations.
Equirectangular projections (ERPs) capture the entire panoramic
scene in a single image, providing a natural representation
for global pose reasoning.
However, their nonuniform spatial distortion~\cite{ling2023panoswin}
can hinder fine-grained geometry recovery.
Cubemaps alleviate this distortion through local perspective
views, making them well suited for detailed geometry prediction.
This distinction is supported by Holo360D~\cite{ou2026holo360d},
which reports higher pose precision with ERP inputs and lower
geometric reconstruction errors with perspective split views.

Together, these observations motivate decoupling the resolution
and representation of the two tasks.
We assign global pose reasoning to low-resolution panoramas
and detailed geometry recovery to high-resolution cubemap views.
A remaining challenge is to preserve the cross-view context
required for consistent geometry reconstruction without
incurring the cost of dense global attention over all
high-resolution tokens.
Recent advances in efficient attention
~\cite{sun2026avggt,wang2026vggt,wang2026flashvggt,wang2026block}
suggest that such context can be captured through more compact
interactions.
Motivated by this observation, we connect the two processing
branches through an efficient communication mechanism.

We propose \textbf{PanoDPG}, a \textbf{task-decoupled dual-branch framework}. Low-resolution ERP features support global multi-view pose reasoning, while high-resolution cubemap features preserve geometric details. A \textbf{register-token-based communication module} exchanges context across representations and cubemap groups, supporting reconstruction with scene-level information. Experiments demonstrate state-of-the-art high-resolution panoramic reconstruction with low computational overhead.

Our contributions are summarized as follows:
\begin{itemize}
    { \item To our knowledge, we provide the first systematic
    empirical study of \textbf{pose--resolution sensitivity
    in feed-forward panoramic reconstruction}, revealing that
    pose accuracy improves from low to moderate resolutions
    but can decline at higher resolutions.}
    
    \item We propose \textbf{PanoDPG}, a \textbf{task-decoupled framework} combining low-resolution ERP pose estimation with high-resolution cubemap geometry reconstruction, tailoring resolution, projection, and interaction to each task for efficient panoramic reconstruction.

    \item We develop \textbf{compact cross-branch and cross-group communication} using register tokens to share global context across pose and geometry branches and cubemap groups without dense attention over all high-resolution tokens.

     % \item Extensive experiments demonstrate that PanoDPG achieves state-of-the-art performance in high-resolution panoramic 3D reconstruction while maintaining low computational overhead.
\end{itemize}

\section{Related Work}

\subsection{Feed-Forward Multi-View Reconstruction}

Traditional multi-view reconstruction relies on iterative SfM and MVS pipelines, including feature matching, pose estimation, triangulation, and bundle adjustment \cite{lowe2004distinctive,schonberger2016structure,yao2018mvsnet,wang2021patchmatchnet,hartley2003BA,wang2026trifold,wang2025learning,wang2026keep,wang2025adstereo}. Recent feed-forward methods replace these stages with a single neural network. DUSt3R \cite{wang2024dust3r} performs dense point-map prediction for image pairs, while VGGT \cite{wang2025vggt} extends this idea to multi-view inputs and jointly predicts camera poses, depth, and point maps. $\pi^3$ \cite{wang2026pi} improves robustness to input-view ordering through permutation-equivariant processing, and subsequent works such as Depth Anything 3 \cite{lin2025depth} and VGGT-$\Omega$ \cite{wang2026vggt} further explore ray-based representations and model scaling. { DAGE \cite{ngo2026dage} also assigns different resolutions to pose and geometry estimation. However, these methods are mainly designed for perspective images and become less effective on panoramic inputs with spherical distortion and high token costs. PanoDPG extends this task-specific design to panoramic reconstruction by jointly selecting resolution and projection representation and enabling communication across representations and cubemap groups.}

\subsection{Panoramic Geometry Estimation}

Panoramic geometry estimation commonly operates either directly on equirectangular projections (ERPs) using distortion-aware or spherical representations, or on multiple perspective views obtained through cubemap or tangent-plane projection \cite{cao2024monocular, eder2019convolutions, sun2021hohonet, tateno2018distortion, yun2023egformer,ou2026geopano}. VGGT-360 \cite{yuan2026vggt} instead applies adaptive perspective projection and correlation-based correction to obtain geometry-consistent panoramic depth. Although these methods effectively reduce projection distortion, they mainly focus on single-panorama geometry estimation.

\subsection{Panoramic Multi-View Reconstruction}

Recent methods extend feed-forward reconstruction to panoramic multi-view inputs. PanoVGGT \cite{guo2026panovggt} jointly predicts poses, depth, and point maps from unordered panoramas using spherical-aware positional embeddings, while Wid3R \cite{jung2026wid3r} supports a broader range of wide-field-of-view cameras through ray-based representations and camera-model tokens. Argus \cite{li2026argus} further investigates metric panoramic reconstruction with large-scale indoor RGB-D data. Nevertheless, existing methods generally use a unified resolution and interaction pattern for pose and geometry estimation. In contrast, PanoDPG adopts task-specific branches: low-resolution ERP features with global interaction for pose estimation, and high-resolution cubemap features for detailed geometry reconstruction. Register-token interaction is further introduced to preserve consistency between the two branches. 
\section{Methodology}
\label{method}

\begin{figure*}
    \centering
    \includegraphics[width=0.9\linewidth]{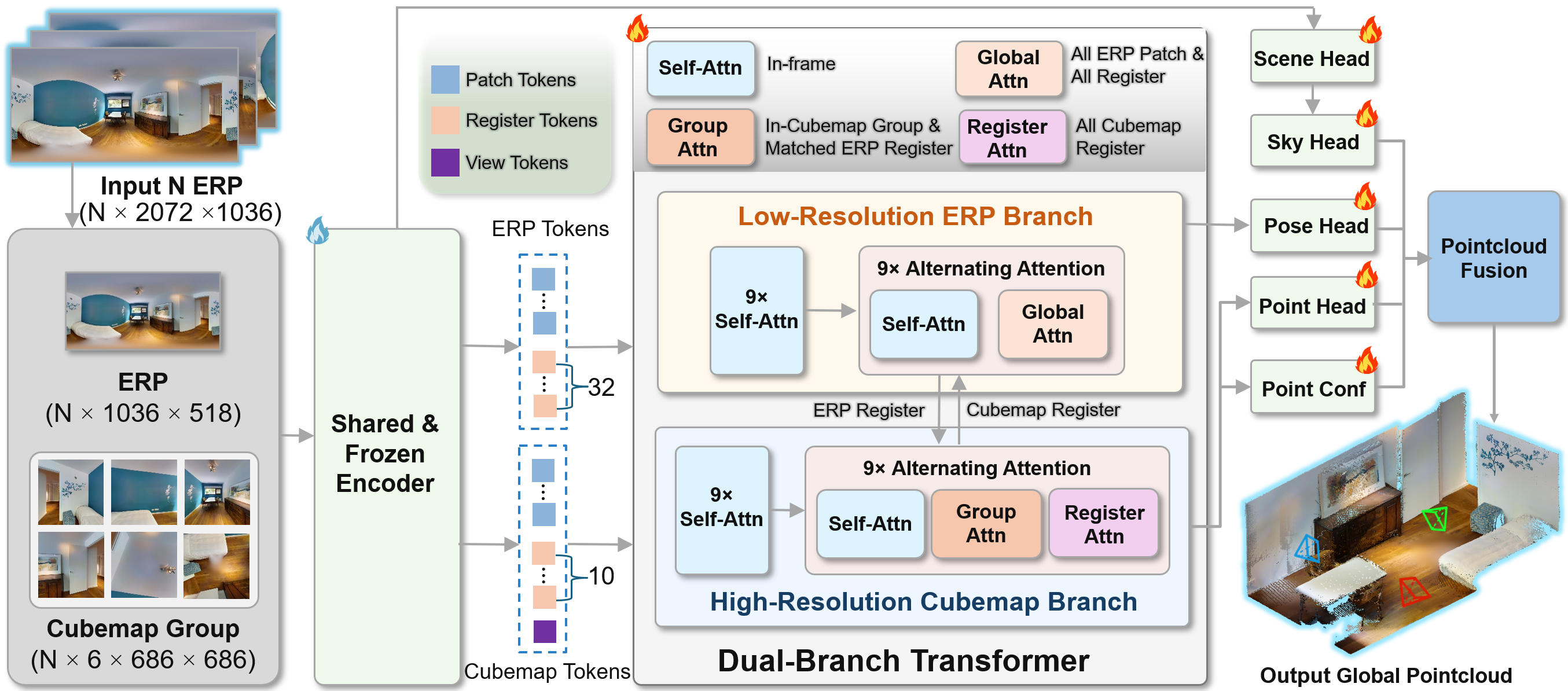}
    % \vspace{-15pt}
    % \caption{Overview of the framework.}
    \caption{Overview of PanoDPG. A shared encoder and dual-branch transformer process ERP and cubemap inputs with register-token communication. Prediction heads estimate poses, point maps, confidence, scene type, and sky masks.}

    \vspace{0 pt}
    \label{fig:framework}
\end{figure*}

{
\subsection{Empirical Analysis}
To guide the design of high-resolution panoramic reconstruction
models, we investigate resolution sensitivity to balance
pose and geometry accuracy against the computational cost
of global attention.
We train variable-resolution PanoVGGT and PanoDPG models and
evaluate each checkpoint at all training resolutions on Holo360D
and Stanford2D3D. Across the tested models and datasets,
\textbf{pose accuracy exhibits an overall non-monotonic response}:
it improves from low to moderate resolutions but declines with
further increases. 

Meanwhile, \textbf{PanoVGGT's point-cloud F1 generally increases
with resolution}, indicating different resolution requirements
for pose and geometry. These findings motivate our use of
moderate-resolution ERP inputs (1036$\times$518) for pose
estimation and high-resolution cubemap inputs
(six 686$\times$686 faces per panorama) for geometry reconstruction.
Detailed experimental results and an analysis of the possible
causes are provided in Appendix ~\ref{app:empirical_analysis}.}

\subsection{Framework Overview}
\label{framework}

Given a sequence of \(N\) panoramic images at 2K resolution, our goal is to jointly estimate the camera poses and dense 3D point cloud. Existing panoramic reconstruction methods~\cite{guo2026panovggt,li2026argus,jung2026wid3r} typically perform pose and geometry estimation using a unified, relatively low-resolution feature representation. Directly scaling this unified paradigm to high-resolution inputs is computationally prohibitive, as the substantially increased number of visual tokens greatly amplifies the cost of dense global interaction~\cite{liu2021swin-trans,shen2025fastvggt,yuan2026infinitevggt}. As discussed in the introduction and empirical analysis, pose and geometry benefit differently from resolution and representation: pose estimation relies on reliable cross-view relationships and benefits from moderate-resolution ERP inputs, whereas dense geometry benefits from fine-grained details and higher-resolution cubemap views with reduced projection distortion.

These mismatches motivate PanoDPG, a task-decoupled dual-branch architecture for panoramic pose estimation and geometry reconstruction. Specifically, the pose branch operates on low-resolution ERP inputs and performs global multi-view interaction to estimate camera poses, whereas the geometry branch processes high-resolution cubemap features to recover fine-grained structures while mitigating spherical distortion~\cite{wang2020bifuse,bai2024glpanodepth}. The two branches are coupled through a register-based interaction module to preserve geometric consistency. 
% {\color{blue}
% \paragraph{Resolution allocation.}
% Our resolution allocation is motivated by a quantitative
% study of panoramic pose estimation
% (Tabs.~\ref{tab:panodpg_pose_correspondence_resolution}--\ref{tab:panovggt_stanford_resolution}
% in the supplementary material). Across the evaluated models
% and datasets, pose accuracy initially improves with increasing
% resolution but declines at higher resolutions, even within
% the training resolution range. These findings motivate our
% choice of 1036$\times$518 ERP inputs for the pose branch,
% balancing pose accuracy and computational cost. We allocate
% higher-resolution cubemap inputs to the geometry branch
% to preserve fine structural details.}

As illustrated in Fig.~\ref{fig:framework}, each input panorama (\(2072\times1036\), 2K) is downsampled to a low-resolution ERP image of size (\(1036\times518\), 1K) for pose estimation, while its original 2K panorama is projected into a high-resolution cubemap group comprising six \(686\times686\) faces for geometry reconstruction. A shared and frozen visual encoder extracts features from both representations. The low-resolution ERP features are processed by the ERP branch, which performs global cross-view interaction to capture scene-level context and estimate camera poses. In parallel, the high-resolution cubemap features are processed by the cubemap branch to preserve fine-grained visual details, reduce the impact of projection distortion, and predict dense local geometry.
 
These branch-specific features are decoded by task-specific heads to predict camera poses, local point maps and point confidence. We attach lightweight scene-classification and sky-mask heads to the pretrained DINOv2 features~\cite{oquab2023dinov2} to distinguish between indoor and outdoor scenes and filter out invalid sky points from the final point map.

\subsection{Shared Feature Encoding}
\label{encoder}
For all ERP images and cubemap faces, we adopt the pretrained \(\pi^3\) encoder to extract features and keep its parameters frozen throughout training. Holo360D~\cite{ou2026holo360d} demonstrates that the frozen \(\pi^3\) encoder provides sufficient representations for accurate pose estimation from ERP inputs and geometry reconstruction from perspective inputs. We therefore share the frozen encoder across the two inputs, avoiding the memory and computation required to back-propagate.

Let \(\mathbf{X}_i^{\mathrm{erp}}\) denote tokens extracted from the \(i\)-th ERP image, and let \(\mathbf{X}_{i,f}^{\mathrm{cube}}\) denote tokens extracted from the \(f\)-th face of the \(i\)-th cubemap group. We organize the encoded features as follows:
\[
\mathbf{F}^{\mathrm{erp}}_i
=
[\mathbf{X}^{\mathrm{erp}}_{i},\mathbf{R}^{\mathrm{erp}}_i],
\]
\[
\mathbf{F}_{i}^{\mathrm{cube}}
=
\left[
\mathbf{X}_{i,1}^{\mathrm{cube}},
\mathbf{R}_{i,1}^{\mathrm{cube}},
\mathbf{v}_{i,1}^{\mathrm{cube}},
\mathbf{X}_{i,2}^{\mathrm{cube}},
\mathbf{R}_{i,2}^{\mathrm{cube}},
\mathbf{v}_{i,2}^{\mathrm{cube}},
\ldots,
\mathbf{X}_{i,6}^{\mathrm{cube}},
\mathbf{R}_{i,6}^{\mathrm{cube}},
\mathbf{v}_{i,6}^{\mathrm{cube}}
\right].
\]
where \(\mathbf{F}_i^{\mathrm{erp}}\) and \(\mathbf{F}_{i}^{\mathrm{cube}}\) denote tokens organized from the \(i\)-th ERP image and the matched cubemap group.
\(\mathbf{R}\) represents register tokens~\cite{darcet2024registers}, and \(\mathbf{v}\) represents a view token associated with an individual cubemap face. Following the framework in Fig. ~\ref{fig:framework}, the ERP tokens contain a small set of ERP register tokens, while cubemap tokens contain cubemap register tokens and a view token. The register tokens are learnable latent tokens that aggregate scene-level information and serve as compact communication interfaces between branches and views.

\subsection{Task-Decoupled Dual-Branch Transformer}
\label{dualbranch}
At this stage, the organized ERP tokens \(\mathbf{F}_i^{\mathrm{erp}}\) and cubemap-group tokens \(\mathbf{F}_i^{\mathrm{cube}}\) are fed into the task-decoupled dual-branch Transformer. The two branches use task-specific resolutions and attention patterns for pose and geometry estimation, respectively. Their main patch-token computation remains decoupled, while compact register tokens facilitate communication across branches.

\noindent \textbf{Low-resolution ERP pose branch.} 
As shown in Fig.~\ref{fig:framework}, the ERP branch operates on low-resolution ERP features to capture inter-frame correspondence for camera pose estimation. It consists of nine intra-frame self-attention layers followed by nine alternating-attention~\cite{wang2025vggt}.

The first nine layers apply self-attention independently within each ERP frame to model interactions among its patch and register tokens. Through this intra-frame interaction, the 32 ERP register tokens aggregate information from the correspondence patch tokens, providing a compact representation of each frame for subsequent in-branch and cross-branch interaction.
Each subsequent alternating-attention block comprises an intra-frame self-attention layer and a global-attention layer. Specifically, the global-attention layer jointly processes the patch and register tokens from all ERP frames, together with the register tokens from all cubemap groups. It thereby establishes cross-frame correspondence and injects geometric context from the cubemap branch.

\noindent \textbf{High-resolution cubemap geometry branch.} 

The cubemap branch processes high-resolution features for dense point-cloud estimation with low impact of spherical distortion. It first applies nine layers of intra-frame self-attention independently to each cubemap face. These layers model their local geometric features. 
The branch then employs nine alternating-attention blocks, each consisting of self-attention, group attention, and register attention. Self-attention continues to preserve the representation within each face. Group attention is performed over the tokens from the same cubemap group together with the register tokens from the matched ERP frame, enabling cross-face geometric interaction and injecting compact scene-level context from the ERP branch. Register attention is applied to the register tokens of all cubemap groups, facilitating global information propagation across groups while avoiding dense interaction among all high-resolution patch tokens.

\subsection{Geometric Consistency Enhancement}
\label{consistency}

PanoDPG decouples pose estimation and geometry reconstruction considering their respective requirements. However, the two branches must remain geometrically coupled: the ERP pose should be aligned with the cubemap point maps in scale, and the point maps from different cubemap groups should be consistent. A straightforward solution is to apply patch-token attention both between the ERP and cubemap branches and across different cubemap groups. However, such interaction would largely eliminate the computational advantage of the task-decoupled design for high-resolution inputs.
Instead of relying on dense patch-token interactions, PanoDPG efficiently enforces global geometric consistency using two complementary mechanisms: Register-token-based interaction.

\noindent\textbf{Cross-branch interaction.}
The two branches exchange information by incorporating register tokens from
the other branch as additional keys and values. In each ERP global-attention
layer, register tokens from all cubemap groups are included as keys and values,
allowing ERP queries to access geometry context across frames. In each cubemap
group-attention layer, only the ERP register tokens from the correspondence
frame are included as keys and values, providing panoramic context to that
cubemap group. Each ERP frame contains 32 register tokens, while each cubemap
group contains 60, with 10 allocated to each face.

\noindent\textbf{Intra-branch register attention.}
Within the cubemap branch, dedicated register attention operates over register
tokens from all cubemap groups. All participating register tokens serve as
queries, keys, and values, allowing each to aggregate information from the
others for cross-group communication. We additionally introduce a view-specific
token for each cubemap face to enhance the modeling of relationships among
faces within each cubemap group.

\section{Training Objective}

We train PanoDPG with complementary geometric losses that supervise local
point maps, ERP camera poses, globally registered point maps, and cubemap-view
poses:
\begin{equation}
\mathcal{L}_{\mathrm{total}}
=
\mathcal{L}_{\mathrm{local}}
+\mathcal{L}_{\mathrm{ERP}}
+0.5\mathcal{L}_{\mathrm{global}}
+0.1\mathcal{L}_{\mathrm{persp}}.
\end{equation}
A single sequence-level scale $s$ normalizes the predictions, while
$s^{\mathrm{gt}}$ normalizes the ground truth. Both scales are shared across
all frames and cubemap views, preventing independent per-view normalization
from concealing relative scale inconsistencies.

\noindent\textbf{Local point-map loss.}
We directly supervise local geometry in each cubemap camera coordinate
system, providing a reconstruction objective that does not depend on
the predicted ERP poses:
\begin{equation}
\mathcal{L}_{\mathrm{local}}
=
\frac{1}{|\Omega|}
\sum_{(t,v,p)\in\Omega}
\left\|
\frac{\hat{\mathbf{X}}_{t,v,p}}{s}
-
\frac{\mathbf{X}_{t,v,p}}{s^{\mathrm{gt}}}
\right\|_1,
\end{equation}
where $\Omega$ is the set of valid pixels, and
$\hat{\mathbf{X}}_{t,v,p}$ and $\mathbf{X}_{t,v,p}$ are the predicted and
ground-truth points at pixel $p$ of cubemap view $v$ in frame $t$.

\noindent\textbf{Camera pose losses.}
The ERP pose loss supervises the camera transformations needed to register
panoramic frames. The perspective pose loss supervises cubemap-view poses across frames,
encouraging the register-attention pathway to learn cross-view
correspondences that support geometric alignment.
For a camera transformation $\mathbf{T}=[\mathbf{R}\mid\mathbf{t}]$, we define
\begin{equation}
d_{\mathrm{pose}}(\hat{\mathbf{T}},\mathbf{T})
=
\|\hat{\mathbf{R}}-\mathbf{R}\|_1
+
\lambda_{\mathrm{trans}}
\left\|
\frac{\hat{\mathbf{t}}}{s}
-
\frac{\mathbf{t}}{s^{\mathrm{gt}}}
\right\|_1,
\end{equation}
where $\lambda_{\mathrm{trans}}=100$ and $\|\cdot\|_1$ denotes the
element-wise $L_1$ norm. The pose losses are
\begin{equation}
\mathcal{L}_{\mathrm{ERP}}
=
\frac{1}{T}\sum_{t=1}^{T}
d_{\mathrm{pose}}
\left(\hat{\mathbf{T}}^{\mathrm{ERP}}_t,\mathbf{T}^{\mathrm{ERP}}_t\right),
\qquad
\mathcal{L}_{\mathrm{persp}}
=
\frac{1}{TV}\sum_{t=1}^{T}\sum_{v=1}^{V}
d_{\mathrm{pose}}
\left(\hat{\mathbf{T}}^{\mathrm{persp}}_{t,v},
\mathbf{T}^{\mathrm{persp}}_{t,v}\right).
\end{equation}
where $T$ is the number of panoramic frames and $V=6$.
Ground-truth cubemap-view poses are derived from the ERP poses and fixed
cubemap rotations, providing geometrically compatible supervision for
the two branches.

\noindent\textbf{Global point loss.}
Separate supervision of local geometry and camera poses does not directly
penalize errors in their composed reconstruction. We therefore transform each
local point prediction into a common ERP reference coordinate system:
\begin{equation}
\hat{\mathbf{X}}^{g}_{t,v,p}
=
\hat{\mathbf{R}}^{\mathrm{ERP}}_t
\mathbf{R}^{c}_v
\hat{\mathbf{X}}_{t,v,p}
+
\hat{\mathbf{t}}^{\mathrm{ERP}}_t,
\end{equation}
where $\mathbf{R}^{c}_v$ maps cubemap view $v$ to the ERP camera frame, and
the six cubemap views share the ERP camera center. The registered points are
then supervised by
\begin{equation}
\mathcal{L}_{\mathrm{global}}
=
\frac{1}{|\Omega|}
\sum_{(t,v,p)\in\Omega}
\left\|
\frac{\hat{\mathbf{X}}^{g}_{t,v,p}}{s}
-
\frac{\mathbf{X}^{g}_{t,v,p}}{s^{\mathrm{gt}}}
\right\|_1.
\end{equation}
Here, $\mathbf{X}^{g}_{t,v,p}$ denotes the corresponding ground-truth point
in the ERP reference coordinate system. This loss jointly constrains the pose
and geometry predictions through their composed transformation, promoting
consistency across branches and cubemap views.
\section{Experiments} 
\label{sec:exp}
\subsection{Experiment Setup} \label{sec:exp_set}
% \textcolor{red}{Zhuoxiao:test why auto blank}
\paragraph{Training Datasets.} For training, we combine PanoCity~\cite{guo2026panovggt}, which contains synthetic outdoor
scenes, Holo360D~\cite{ou2026holo360d}, which contains
real-world indoor and outdoor scenes; Matterport3D~\cite{chang2017matterport3d}
and Stanford2D3D~\cite{armeni2017joint}, which contain real-world indoor
scenes.
To account for differences in dataset size and scene distribution, we sample
training data from Holo360D, Matterport3D, PanoCity, and Stanford2D3D
at a fixed ratio of 3:3:3:1, respectively. This mixed-data strategy exposes the model to diverse indoor and outdoor environments while preventing the largest dataset from dominating the training process.

\paragraph{Evaluation Datasets and Evaluation Metrics.} 
For evaluation, we benchmark PanoDPG on four panoramic datasets: Matterport3D, PanoCity, Stanford2D3D, and Holo360D. We follow the dataset splits used by PanoVGGT~\cite{guo2026panovggt} for Matterport3D, PanoCity, and Stanford2D3D, while adopting the official split of Holo360D~\cite{ou2026holo360d}.

For Matterport3D, PanoCity, and Stanford2D3D, we evaluate each sequence using
up to five panoramic frames. Sequences with five or fewer frames use all
available frames; otherwise, five frames are randomly sampled. For Holo360D, we partition each long sequence chronologically into
15-frame subsequences and randomly sample five frames from each subsequence for evaluation.

We evaluate camera pose accuracy and point cloud reconstruction quality. For camera pose, We report AUC@5 and AUC@30, together with the mean rotation error
($R_{\mathrm{mean}}$) and mean translation direction error
($T_{\mathrm{mean}}$). For reconstructed point clouds, we report accuracy (Acc), completeness (Comp), which jointly measure geometric precision. { All metrics are computed consistently across the four datasets. Detailed metric definitions, point-cloud alignment, and
aggregation protocols are provided in
Appendix~\ref{app:evaluation_metrics}.}

\begin{figure*}
    \centering
    \includegraphics[width=0.8\linewidth]{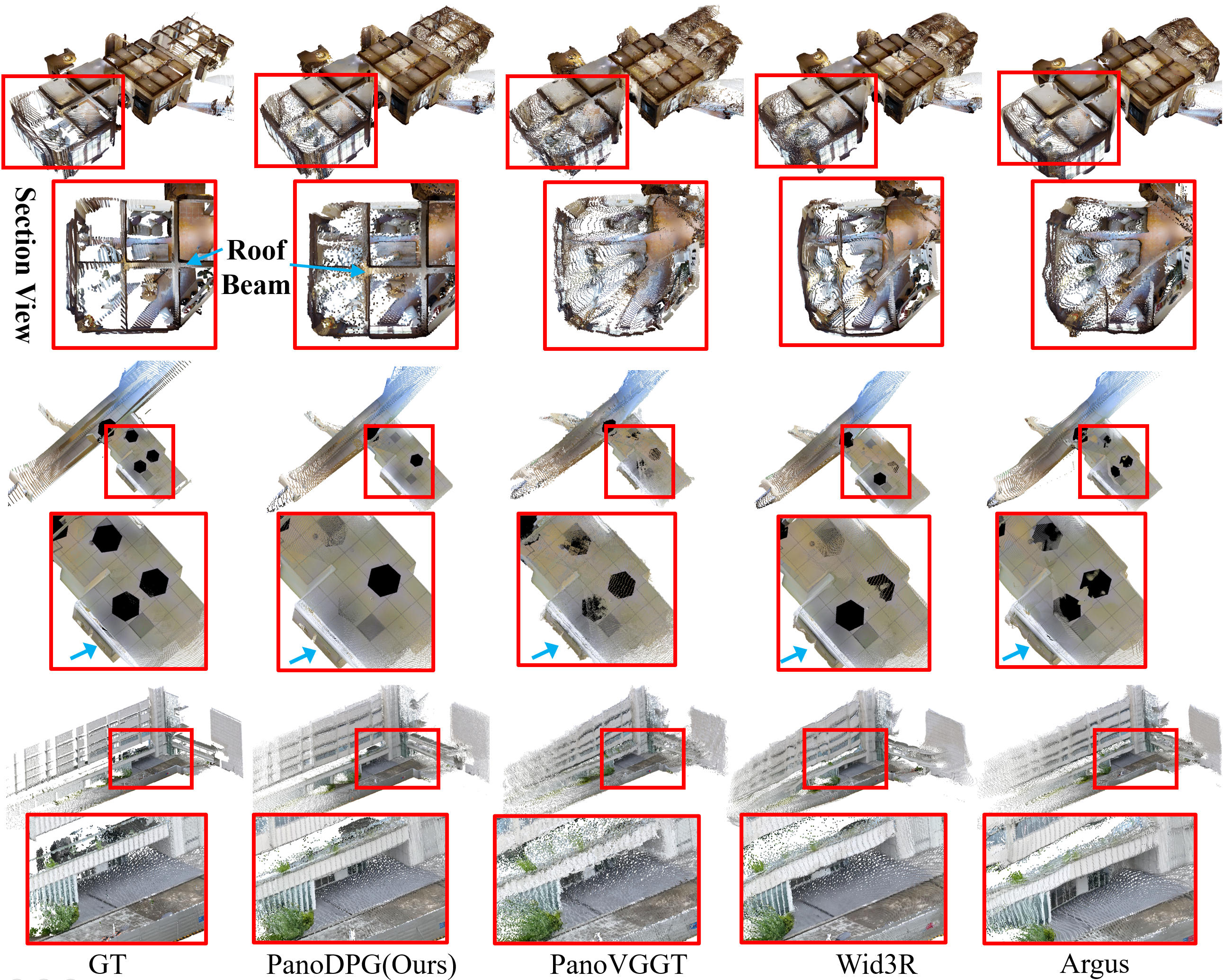}
    % \vspace{-15pt}
    \caption{Qualitative comparison of panoramic 3D reconstruction on indoor and
outdoor scenes. We compare PanoDPG with PanoVGGT, Wid3R, and Argus, with
enlarged regions highlighting local structures and geometric details such as
roof beams and floor boundaries.}

    \vspace{0 pt}
    \label{fig:qualitative}
\end{figure*}

\subsection{Qualitative and Quantitative Evaluation} \label{sec:eval}

\paragraph{Comparative Baselines.} We compare PanoDPG with three recent feed-forward reconstruction methods, including PanoVGGT ~\cite{guo2026panovggt}, Argus ~\cite{li2026argus}, Wid3R ~\cite{jung2026wid3r}. All methods are evaluated on the four datasets described above. For each method, we evaluate both its publicly released pretrained checkpoint and a version independently fine-tuned on the same training splits used to train PanoDPG. 

Due to GPU memory constraints, we train PanoVGGT, Argus, and Wid3R at $1036 \times 518$, matching PanoDPG's training frame-count range of 2 to 10. For a fair comparison, we compute point-cloud metrics for all methods on a common \(1036\times518\) ERP grid. PanoDPG's predictions are also projected onto a $1036 \times 518$ ERP grid before computing evaluation metrics against the ground truth.

\paragraph{Evaluation.}
{We evaluate two separately trained PanoDPG configurations. The matched 1K configuration uses 1036×518 ERP inputs and six 350×350 cubemap faces per panorama. The 2K configuration uses 1036×518 ERP inputs for pose estimation and six 686×686 cubemap faces sampled from 2072×1036 panoramas for geometry reconstruction.}

 As shown in Tab. ~\ref{tab:compari_pose} and Tab. ~\ref{tab:compari_point}, PanoDPG achieves state-of-the-art or highly competitive performance on both camera pose estimation and point cloud reconstruction across most datasets. 
 
%  Notably, changing PanoDPG's input resolution from $2072 \times 1036$ to
% $1036 \times 518$ causes only marginal changes in pose and point-cloud accuracy. In contrast, PanoVGGT exhibits a substantial performance degradation under the $2072 \times 1036$ setting. This result suggests that PanoDPG is less sensitive to changes in input resolution.

 Moreover, as illustrated in Fig. ~\ref{fig:qualitative}, PanoDPG produces high-fidelity visual reconstructions in both indoor and outdoor scenes, outperforming previous methods in terms of structural completeness and visual quality. {The depth map evaluation in Fig.~\ref{fig:depth} and Tab.~\ref{tab:depth_boundary_consistency} in the supplement further demonstrates PanoDPG’s ability to recover finer-grained details. We attribute these improvements to its ability to scale to high-resolution inputs and its use of lower-distortion cubemaps for geometric reconstruction.}

\begin{table*}[!ht]
\centering
\small
\setlength{\tabcolsep}{1pt}
\renewcommand{\arraystretch}{0.4}
\caption{ Quantitative evaluation of camera pose estimation on Holo360D,
Matterport3D, Stanford2D3D, and PanoCity. We report AUC@30$\uparrow$,
AUC@5$\uparrow$, mean rotation error (Rmean$\downarrow$), and mean
translation direction error (Tmean$\downarrow$).
An asterisk denotes a retrained model.
Pink and orange indicate the best and second-best results, respectively.}
\label{tab:compari_pose}

\resizebox{\textwidth}{!}{
\begin{tabular}{l|cccc|cccc|cccc|cccc}
\toprule
& \multicolumn{4}{c|}{\textbf{Holo360D}}
& \multicolumn{4}{c|}{\textbf{Matterport3D}}
& \multicolumn{4}{c|}{\textbf{Stanford2D3D}}
& \multicolumn{4}{c}{\textbf{PanoCity}} \\
\cmidrule(lr){2-5}
\cmidrule(lr){6-9}
\cmidrule(lr){10-13}
\cmidrule(lr){14-17}

Method
& AUC@30$\uparrow$ & AUC@5$\uparrow$ & Rmean$\downarrow$ & Tmean$\downarrow$
& AUC@30$\uparrow$ & AUC@5$\uparrow$ & Rmean$\downarrow$ & Tmean$\downarrow$
& AUC@30$\uparrow$ & AUC@5$\uparrow$ & Rmean$\downarrow$ & Tmean$\downarrow$
& AUC@30$\uparrow$ & AUC@5$\uparrow$ & Rmean$\downarrow$ & Tmean$\downarrow$ \\
\midrule

Argus
& 0.417 & 0.033 & 19.848 & 17.610
& 0.954 & 0.792 & 2.448 & 1.545
& 0.911 & 0.832 & 5.778 & 5.015
& 0.944 & 0.768 & 0.692 & 2.241 \\

Argus$^\ast$
& 0.954 & 0.781 & 0.996 & 1.723
& 0.978 & 0.917 & 1.316 & 1.237
& 0.990 & 0.952 & 0.602 & 0.580
& 0.989 & 0.943 & 0.314 & 0.683 \\
\midrule

Wid3R
& 0.877 & 0.445 & 2.396 & 3.777
& 0.978 & 0.906 & 1.771 & 0.948
& 0.942 & 0.830 & 4.381 & 2.129
& 0.002 & 0.000 & 1.044 & 87.252 \\

Wid3R$^\ast$
& 0.928 & 0.674 & 0.857 & 2.645
& 0.970 & 0.825 & 0.826 & 1.252
& 0.970 & 0.829 & 0.917 & 1.184
& 0.996 & 0.975 & 0.216 & 0.486 \\
\midrule

PanoVGGT 
& 0.935 & 0.737 & 1.219 & 2.445
& 0.990 & 0.942 & 0.679 & 0.594
& 0.979 & 0.956 & 0.859 & 0.851
& \cellcolor[HTML]{FFCE93}0.999
& \cellcolor[HTML]{FFCCC9}\textbf{0.997}
& 0.098
& \cellcolor[HTML]{FFCE93}0.148 \\

PanoVGGT$^\ast$ 
& \cellcolor[HTML]{FFCE93}0.975
& 0.883
& 0.539
& 1.133
& \cellcolor[HTML]{FFCE93}0.994
& \cellcolor[HTML]{FFCE93}0.969
& 0.538
& \cellcolor[HTML]{FFCCC9}\textbf{0.476}
& 0.975 & 0.945 & 2.058 & 1.191
& \cellcolor[HTML]{FFCCC9}\textbf{1.000}
& \cellcolor[HTML]{FFCCC9}\textbf{0.997}
& \cellcolor[HTML]{FFCE93}0.097
& \cellcolor[HTML]{FFCCC9}\textbf{0.142} \\
\midrule

\textbf{PanoDPG} (1K)
& \cellcolor[HTML]{FFCCC9}\textbf{0.980}
& \cellcolor[HTML]{FFCCC9}\textbf{0.907}
& \cellcolor[HTML]{FFCCC9}\textbf{0.374}
& \cellcolor[HTML]{FFCCC9}\textbf{1.006}
& \cellcolor[HTML]{FFCCC9}\textbf{0.995}
& \cellcolor[HTML]{FFCCC9}\textbf{0.972}
& \cellcolor[HTML]{FFCCC9}\textbf{0.462}
& 0.486
& \cellcolor[HTML]{FFCCC9}\textbf{0.996}
& \cellcolor[HTML]{FFCCC9}\textbf{0.980}
& \cellcolor[HTML]{FFCCC9}\textbf{0.408}
& \cellcolor[HTML]{FFCCC9}\textbf{0.470}
& 0.998
& \cellcolor[HTML]{FFCE93}0.993
& 0.113
& 0.279 \\

\textbf{PanoDPG} (2K)
& \cellcolor[HTML]{FFCCC9}\textbf{0.980}
& \cellcolor[HTML]{FFCE93}0.903
& \cellcolor[HTML]{FFCE93}0.380
& \cellcolor[HTML]{FFCE93}1.035
& \cellcolor[HTML]{FFCCC9}\textbf{0.995}
& \cellcolor[HTML]{FFCE93}0.969
& \cellcolor[HTML]{FFCE93}0.465
& \cellcolor[HTML]{FFCE93}0.481
& \cellcolor[HTML]{FFCE93}0.995
& \cellcolor[HTML]{FFCE93}0.975
& \cellcolor[HTML]{FFCE93}0.423
& \cellcolor[HTML]{FFCE93}0.500
& 0.998
& \cellcolor[HTML]{FFCE93}0.993
& \cellcolor[HTML]{FFCCC9}\textbf{0.096}
& 0.247 \\

\bottomrule
\end{tabular}
}
\end{table*}

\begin{table*}[!ht]
\centering
\small
\setlength{\tabcolsep}{5pt}
\renewcommand{\arraystretch}{0.7}

\caption{ Quantitative evaluation of point-cloud reconstruction. Acc. and Comp. denote accuracy and completeness errors, respectively, for which lower values are better. A superscript $^\ast$ denotes a retrained model. Pink and orange backgrounds indicate the best and second-best results, respectively.}
\label{tab:compari_point}

% \resizebox{\textwidth}{!}{%
\begin{tabular}{l|cc|cc|cc|cc}
\toprule
& \multicolumn{2}{c|}{\textbf{Holo360D}}
& \multicolumn{2}{c|}{\textbf{Matterport3D}}
& \multicolumn{2}{c|}{\textbf{Stanford2D3D}}
& \multicolumn{2}{c}{\textbf{PanoCity}} \\
\cmidrule(lr){2-3}
\cmidrule(lr){4-5}
\cmidrule(lr){6-7}
\cmidrule(lr){8-9}
Method
& Acc.$\downarrow$ & Comp.$\downarrow$
& Acc.$\downarrow$ & Comp.$\downarrow$
& Acc.$\downarrow$ & Comp.$\downarrow$
& Acc.$\downarrow$ & Comp.$\downarrow$ \\
\midrule

Argus
& 0.837 & 0.819
& 0.085 & 0.066
& 0.186 & 0.175
& 0.917 & 0.899 \\

Argus$^\ast$
& 0.182 & 0.163
& 0.048 & 0.044
& \cellcolor[HTML]{FFCE93}0.033 & 0.032
& 0.238 & 0.227 \\
\midrule

Wid3R
& 0.288 & 0.237
& 0.062 & 0.049
& 0.200 & 0.129
& 1.000 & 1.000 \\

Wid3R$^\ast$
& 0.169 & 0.126
& 0.037 & 0.027
& 0.037 & \cellcolor[HTML]{FFCE93}0.026
& 0.242 & 0.210 \\
\midrule

PanoVGGT
& 0.185 & 0.147
& 0.064 & 0.027
& 0.060 & 0.049
& 0.156 & \cellcolor[HTML]{FFCE93}0.139 \\

PanoVGGT$^\ast$
& 0.115 & 0.084
& \cellcolor[HTML]{FFCCC9}\textbf{0.032}
& \cellcolor[HTML]{FFCCC9}\textbf{0.021}
& 0.082 & 0.073
& \cellcolor[HTML]{FFCE93}0.154
& \cellcolor[HTML]{FFCE93}0.139 \\
\midrule

\textbf{PanoDPG} (1K)
& \cellcolor[HTML]{FFCE93}0.106
& \cellcolor[HTML]{FFCCC9}\textbf{0.071}
& \cellcolor[HTML]{FFCE93}0.035
& \cellcolor[HTML]{FFCE93}0.024
& \cellcolor[HTML]{FFCCC9}\textbf{0.031}
& \cellcolor[HTML]{FFCCC9}\textbf{0.023}
& 0.176 & 0.167 \\

\textbf{PanoDPG} (2K)
& \cellcolor[HTML]{FFCCC9}\textbf{0.105}
& \cellcolor[HTML]{FFCE93}0.076
& \cellcolor[HTML]{FFCCC9}\textbf{0.032}
& \cellcolor[HTML]{FFCCC9}\textbf{0.021}
& 0.034 & 0.028
& \cellcolor[HTML]{FFCCC9}\textbf{0.143}
& \cellcolor[HTML]{FFCCC9}\textbf{0.133} \\

\bottomrule
\end{tabular}
% }
\end{table*}

\subsection{Ablation Study} \label{sec:abl}
{Tab.~\ref{tab:abl} compares five configurations on Holo360D, where FE and TE denote frozen and trainable encoders, respectively:
(1) Single-branch ERP (FE): Provides strong pose accuracy but poor geometric reconstruction.
(2) Single-branch ERP (TE): Substantially improves geometry over the frozen-encoder baseline while maintaining comparable pose accuracy.
(3) Single-branch cubemap + RBI (FE): Retains cross-group communication but performs substantially worse than the complete model, highlighting the contribution of the ERP branch.
(4) Dual-branch (FE): Improves geometry over the frozen ERP baseline but reduces pose accuracy without feature communication.
(5) Dual-branch + RBI (FE): Restores pose AUC@5 and further improves geometry, supporting the combined design of task decoupling and register-token interaction.}

\begin{table*}[t]
\centering
\small
\setlength{\tabcolsep}{2pt}
\renewcommand{\arraystretch}{0.5}

\caption{Ablation study of PanoDPG. FE and TE denote frozen and trainable encoders, respectively.}
\label{tab:abl}
\resizebox{0.7\textwidth}{!}{
\begin{tabular}{l|cc|ccc}
\toprule
Configuration
& \multicolumn{2}{c|}{Point Cloud}
& \multicolumn{3}{c}{Camera Pose} \\
\cmidrule(lr){2-3}
\cmidrule(lr){4-6}
& Acc.$\downarrow$ & Comp.$\downarrow$
& AUC@5$\uparrow$ & Rmean$\downarrow$ & Tmean$\downarrow$ \\
\midrule

Single-branch ERP (FE)
& 0.947 & 0.969
& \cellcolor[HTML]{FFCCC9}\textbf{0.903} & 0.398 & 1.037 \\
Single-branch ERP (TE)
& 0.123 & 0.096
& 0.901 & \cellcolor[HTML]{FFCCC9}\textbf{0.367} & 1.057 \\

Single-branch Cubemap + RBI(FE)
& 0.272 & 0.179
& 0.144 & 12.17 & 20.46 \\

Dual-branch (FE)
& 0.126 & 0.089
& 0.819 & 0.655 & 1.612 \\

Dual-branch + RBI (FE)
& \cellcolor[HTML]{FFCCC9}\textbf{0.105} & \cellcolor[HTML]{FFCCC9}\textbf{0.076}
& \cellcolor[HTML]{FFCCC9}\textbf{0.903} & 0.380 & \cellcolor[HTML]{FFCCC9}\textbf{1.035} \\

\bottomrule
\end{tabular}
}
\end{table*}

\subsection{Efficiency Evaluation}
\label{sec:efficiency}

\begin{figure*}[t]
\centering

% 左侧表格
\begin{minipage}[t]{0.47\textwidth}
\vspace{0pt}
\centering

\captionof{table}{Maximum number of input frames supported for training
at 2K resolution on an NVIDIA A800 GPU with 80\,GB memory.}
\label{tab:gpu_mem}

\vspace{3pt}

\scriptsize
\setlength{\tabcolsep}{2.5pt}
\renewcommand{\arraystretch}{1.0}

\resizebox{\linewidth}{!}{%
\begin{tabular}{l|c|c|c}
\toprule
Method & Mem. & Max. Frames & Scale-up \\
\midrule
Argus & 80\,GB & 2 & 1.0$\times$ \\
Wid3R & 80\,GB & 3 & 1.5$\times$ \\
PanoVGGT & 80\,GB & 4 & 2.0$\times$ \\
\cellcolor[HTML]{FFCCC9}\textbf{PanoDPG}
& \cellcolor[HTML]{FFCCC9}\textbf{80\,GB}
& \cellcolor[HTML]{FFCCC9}\textbf{10}
& \cellcolor[HTML]{FFCCC9}\textbf{5.0$\times$} \\
\bottomrule
\end{tabular}%
}
\end{minipage}
\hfill
% 右侧图片
\begin{minipage}[t]{0.47\textwidth}
\vspace{0pt}
\centering

\vspace{3pt}

\includegraphics[
    width=0.9\linewidth,
    height=0.24\textheight,
    keepaspectratio
]{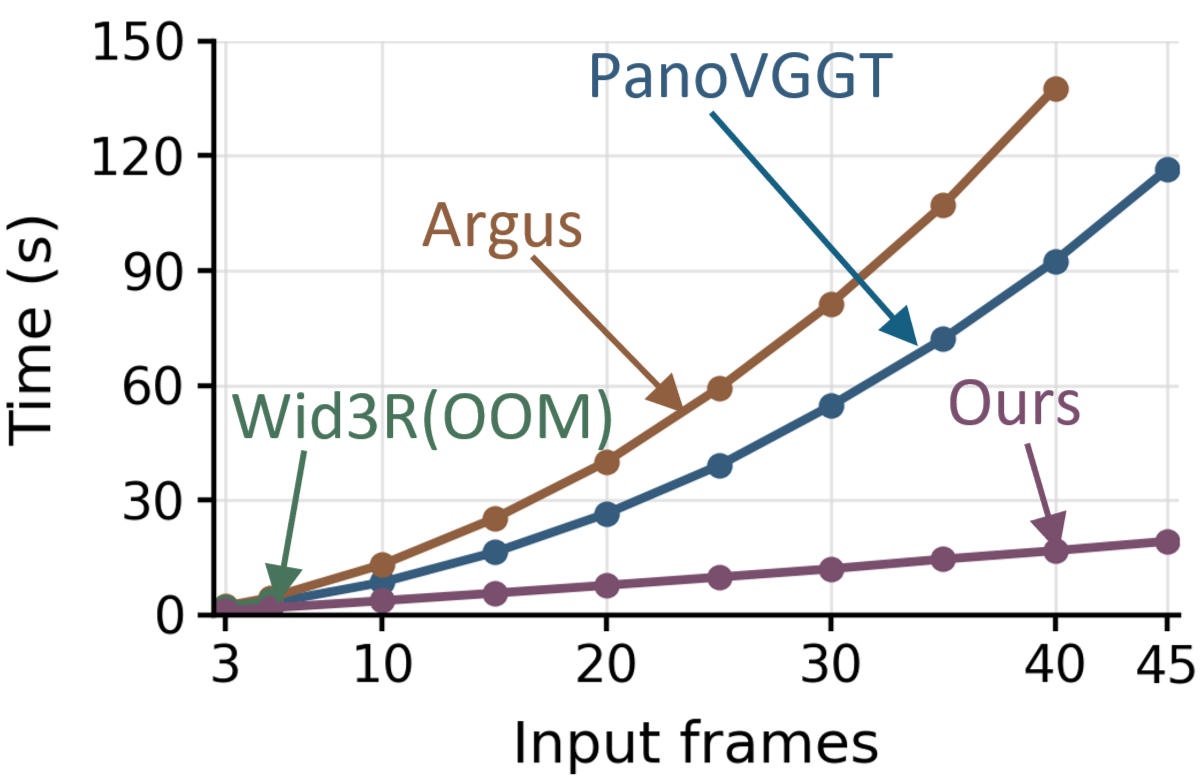}
\vspace{-12pt}
\captionof{figure}{Run time evaluation.}
\label{fig:run_time}
\end{minipage}

\end{figure*}

We evaluate training capacity for panoramic reconstruction at 2072 × 1036 resolution. Table~\ref{tab:gpu_mem} reports the maximum
number of input frames supported during training on a single NVIDIA A800 GPU
with 80\,GB of memory. PanoDPG supports 10 frames, compared with 2 for Argus,
3 for Wid3R, and 4 for PanoVGGT, enabling training with $2.5\times$ as many
frames as PanoVGGT under the same GPU memory budget.

At 2072 × 1036, we further measure inference time with 3 to 45 input frames.
As shown in Fig.~\ref{fig:run_time}, PanoDPG consistently achieves the lowest
latency across all tested sequence lengths. With 45 frames, it achieves
approximately $6.0\times$ speedup over the next-fastest method, PanoVGGT. Together, these results demonstrate the efficiency of our task-decoupled dual-branch architecture, which supports scaling to higher input resolutions and longer sequences while enabling more frames during training and faster inference.

{We additionally evaluate inference efficiency at 1036×518, using six 350×350 cubemap faces per panorama for PanoDPG (Fig. ~\ref{fig:run_time_1k} and Tab.~\ref{tab:latency_memory} in the supplementary material). PanoDPG becomes the fastest method from 40 frames onward among the tested sequence lengths. At 200 frames, it reduces inference time by 33.3$\%$ relative to PanoVGGT, with higher peak GPU memory usage.}

{
\subsection{Additional Evaluations}
\label{sec:additional_evaluations}

\paragraph{Longer input sequences.}
Tab.~\ref{tab:holo360d_10frame} evaluates reconstruction on Holo360D using
10-frame inputs. Both PanoDPG configurations achieve
lower point-cloud errors and higher pose AUC than the
fine-tuned baselines. The 1K configuration obtains the
highest AUC@5 and AUC@30, while the 2K configuration
achieves the lowest point-cloud accuracy error,
demonstrating PanoDPG's effectiveness with longer inputs.

\paragraph{Interaction mechanisms.}
Tab.~\ref{tab:interaction_comparison} compares register-token interaction with
FlashVGGT-style attention \cite{wang2026flashvggt} and a DAGE-style adapter \cite{ngo2026dage} on
Matterport3D and Holo360D. Our design achieves better
pose estimation and lower point-cloud accuracy error
on both datasets. It also improves completeness on
Matterport3D, although completeness on Holo360D is
slightly worse. These results support the effectiveness
of register tokens for compact communication across
representations and cubemap groups.

\paragraph{Zero-shot generalization.}
Tab.~\ref{tab:realsee_point_pose} reports zero-shot evaluation on Realsee3D \cite{li2026argus},
which is excluded from training. PanoDPG (2K) achieves
the lowest point-cloud accuracy and completeness errors,
the highest pose AUC, and the lowest rotation and
translation direction errors among the evaluated methods.
These results demonstrate its generalization to an
unseen dataset. Additional depth and boundary evaluations
are provided in Tab.~\ref{tab:depth_boundary_consistency} of the supplementary material.
}

\providecommand{\bestresult}[1]{%
    \cellcolor[HTML]{FFCCC9}\textbf{#1}}
\providecommand{\secondresult}[1]{%
    \cellcolor[HTML]{FFCE93}#1}

\begin{table*}[!ht]
\centering
\footnotesize
\setlength{\tabcolsep}{4pt}
\renewcommand{\arraystretch}{1.0}
\caption{ Quantitative evaluation of point-cloud reconstruction and
 pose estimation on Holo360D using 10-frame inputs.
PanoDPG is evaluated at 1K (1036$\times$518) and
2K (2072$\times$1036) resolutions.}
\label{tab:holo360d_10frame}

\begin{tabular*}{\textwidth}{@{\extracolsep{\fill}}l|cc|cccc@{}}
\toprule
& \multicolumn{2}{c|}{\textbf{Point Cloud}}
& \multicolumn{4}{c}{\textbf{Camera Pose}} \\
\cmidrule(lr){2-3}
\cmidrule(lr){4-7}

Method
& Acc.$\downarrow$
& Comp.$\downarrow$
& AUC@5$\uparrow$
& AUC@30$\uparrow$
& $R_{\mathrm{mean}}$ ($^\circ$)$\downarrow$
& $T_{\mathrm{mean}}$ ($^\circ$)$\downarrow$ \\
\midrule

Argus$^\ast$
& 0.1004 & 0.0859
& 0.4909 & 0.8590 & 0.7625 & 5.0049 \\

Wid3R$^\ast$
& 0.1049 & 0.0737
& 0.3397 & 0.7819 & 0.7047 & 7.7195 \\

PanoVGGT$^\ast$
& 0.0960 & 0.0699
& 0.4307 & 0.8360 & 0.6908 & 5.7543 \\
\midrule

\textbf{PanoDPG} (1K)
& \secondresult{0.0848}
& \bestresult{0.0531}
& \bestresult{0.6238}
& \bestresult{0.9037}
& \secondresult{0.2343}
& \bestresult{3.5825} \\

\textbf{PanoDPG} (2K)
& \bestresult{0.0812}
& \secondresult{0.0542}
& \secondresult{0.6096}
& \secondresult{0.8995}
& \bestresult{0.2329}
& \secondresult{3.7175} \\

\bottomrule
\end{tabular*}
\end{table*}

% Requires: booktabs, graphicx, and \usepackage[table]{xcolor}

\providecommand{\bestresult}[1]{%
    \cellcolor[HTML]{FFCCC9}\textbf{#1}}
\providecommand{\secondresult}[1]{%
    \cellcolor[HTML]{FFCE93}#1}

\definecolor{metricgaincolor}{HTML}{C62828}
\definecolor{metricdropcolor}{HTML}{2E7D32}
\providecommand{\metricgain}[1]{%
    {\scriptsize\textcolor{metricgaincolor}{(#1)}}}
\providecommand{\metricdrop}[1]{%
    {\scriptsize\textcolor{metricdropcolor}{(#1)}}}

\begin{table*}[!ht]
\centering
\small
\setlength{\tabcolsep}{3pt}
\renewcommand{\arraystretch}{1.1}
\caption{ Comparison of interaction mechanisms on Matterport3D
and Holo360D. Parenthesized changes
are relative to the DAGE-style adapter: red indicates improvement
and green indicates degradation. AUC changes are reported in
percentage points (pp); error changes are relative percentages.}
\label{tab:interaction_comparison}

\resizebox{\textwidth}{!}{
\begin{tabular}{ll|cccc|cc}
\toprule
& & \multicolumn{4}{c|}{\textbf{Camera Pose}}
  & \multicolumn{2}{c}{\textbf{Point Cloud}} \\
\cmidrule(lr){3-6}
\cmidrule(lr){7-8}

Dataset & Interaction mechanism
& $R_{\mathrm{mean}}$ ($^\circ$)$\downarrow$
& $T_{\mathrm{mean}}$ ($^\circ$)$\downarrow$
& AUC@5$\uparrow$
& AUC@30$\uparrow$
& Acc.$\downarrow$
& Comp.$\downarrow$ \\
\midrule

MP3D & FlashVGGT-style attention
& 0.630
& 0.864
& 0.908
& 0.984
& \secondresult{0.036}
& \secondresult{0.024} \\

& DAGE-style adapter
& \secondresult{0.498}
& \secondresult{0.510}
& \secondresult{0.964}
& \secondresult{0.994}
& \secondresult{0.036}
& 0.025 \\

& \textbf{Register tokens (Ours)}
& \bestresult{0.465}\,\metricgain{$\downarrow6.6\%$}
& \bestresult{0.481}\,\metricgain{$\downarrow5.7\%$}
& \bestresult{0.969}\,\metricgain{$\uparrow0.5\,\mathrm{pp}$}
& \bestresult{0.995}\,\metricgain{$\uparrow0.1\,\mathrm{pp}$}
& \bestresult{0.032}\,\metricgain{$\downarrow11.1\%$}
& \bestresult{0.021}\,\metricgain{$\downarrow16.0\%$} \\
\midrule

Holo360D & FlashVGGT-style attention
& 0.953
& 1.854
& 0.815
& 0.955
& 0.108
& \bestresult{0.071} \\

& DAGE-style adapter
& \secondresult{0.901}
& \secondresult{1.292}
& \secondresult{0.893}
& \secondresult{0.975}
& \secondresult{0.106}
& \secondresult{0.072} \\

& \textbf{Register tokens (Ours)}
& \bestresult{0.380}\,\metricgain{$\downarrow57.8\%$}
& \bestresult{1.035}\,\metricgain{$\downarrow19.9\%$}
& \bestresult{0.903}\,\metricgain{$\uparrow1.0\,\mathrm{pp}$}
& \bestresult{0.980}\,\metricgain{$\uparrow0.5\,\mathrm{pp}$}
& \bestresult{0.105}\,\metricgain{$\downarrow0.9\%$}
& 0.076\,\metricdrop{$\uparrow5.6\%$} \\

\bottomrule
\end{tabular}
}
\end{table*}

\begin{table*}[!ht]
\centering
\footnotesize
\setlength{\tabcolsep}{4pt}
\renewcommand{\arraystretch}{1.0}
\caption{ Quantitative evaluation on Realsee3D.}
\label{tab:realsee_point_pose}

\begin{tabular*}{\textwidth}{@{\extracolsep{\fill}}l|cc|cccc@{}}
\toprule
& \multicolumn{2}{c|}{\textbf{Point Cloud}}
& \multicolumn{4}{c}{\textbf{Camera Pose}} \\
\cmidrule(lr){2-3}
\cmidrule(lr){4-7}

Method
& Acc.$\downarrow$
& Comp.$\downarrow$
& AUC@5$\uparrow$
& AUC@30$\uparrow$
& $R_{\mathrm{mean}}$ ($^\circ$)$\downarrow$
& $T_{\mathrm{mean}}$ ($^\circ$)$\downarrow$ \\
\midrule

Argus$^\ast$
& \secondresult{0.0260}
& \secondresult{0.0172}
& 0.9310
& 0.9885
& 0.6982
& 0.6780 \\

Wid3R$^\ast$
& 0.0293
& 0.0191
& 0.9055
& 0.9843
& 0.7994
& 0.7446 \\

PanoVGGT$^\ast$
& 0.0354
& 0.0229
& 0.8577
& 0.9763
& 0.9649
& 0.8967 \\
\midrule

\textbf{PanoDPG} (1K)
& 0.0281
& 0.0184
& \secondresult{0.9874}
& \secondresult{0.9962}
& \secondresult{0.6203}
& \secondresult{0.4429} \\

\textbf{PanoDPG} (2K)
& \bestresult{0.0258}
& \bestresult{0.0169}
& \bestresult{0.9889}
& \bestresult{0.9965}
& \bestresult{0.5166}
& \bestresult{0.4103} \\

\bottomrule
\end{tabular*}
\end{table*}
\section{Conclusion}

We presented PanoDPG, a task-decoupled framework for efficient
high-resolution panoramic 3D reconstruction. Our systematic
empirical study across models and datasets reveals that pose
accuracy peaks at moderate resolutions and can decline with
further increases, even within the training resolution range.
Together with the geometric benefits of higher resolution,
this finding motivates moderate-resolution ERP pose estimation
and high-resolution cubemap geometry reconstruction.
Register tokens provide compact communication across branches
and cubemap groups. Experiments demonstrate accurate
reconstruction across diverse panoramic datasets, faster
inference at high resolution, and support for longer
training sequences.
\clearpage

\subsection*{AI use statement}

We used generative AI tools to assist with manuscript drafting and revision, language editing, LaTeX preparation, and cross-section consistency checks. AI tools also supported discussions and refinement of methodological descriptions and interpretations of experimental results. AI-generated suggestions were treated as draft material requiring author verification and were not used as experimental evidence or as independent validation of mathematical, algorithmic, or empirical claims. All retained AI-assisted content, including technical descriptions, references, and interpretations of results, was manually checked by the authors against the implementation, experimental records, and cited literature. The pretrained models used within PanoDPG are components of the evaluated method, and their roles are described in Section 3. The authors take full responsibility for the research design, implementation, experiments, results, references, and conclusions, including the accuracy of all AI-assisted content retained in the final manuscript.

\subsection*{Ethics statement}

This work studies panoramic 3D reconstruction using the existing PanoCity, Holo360D, Matterport3D, and Stanford2D3D datasets. It does not involve new data collection, human-subject experiments, identification of individuals, or inference of personal attributes. Nevertheless, real-world panoramic imagery and reconstructed 3D scenes may contain people, private indoor spaces, location information, or other privacy-sensitive content. The use and redistribution of these datasets and derived reconstructions should therefore comply with the original datasets' licenses, access conditions, and applicable privacy requirements. Reconstruction and pose-estimation errors may also affect downstream applications such as robotic perception, navigation, digital mapping, and virtual reality. PanoDPG does not provide a safety guarantee and should be independently validated, together with appropriate privacy and failure-handling safeguards, before deployment in safety-critical or privacy-sensitive settings.

\subsection*{Reproducibility statement}

Section 3 describes the PanoDPG architecture, input representations and resolutions, dual-branch attention patterns, and register-token-based communication mechanisms. Section 4 specifies the training objective and geometric supervision. Section 5.1 reports the training and evaluation datasets, dataset sampling ratios, evaluation splits, sequence construction procedures, and metrics. Section 5.2 describes the evaluated baselines, fine-tuning protocol, and input- and output-resolution alignment used for fair comparison. Sections 5.3 and 5.4 provide component ablations and the efficiency and scalability evaluation protocols, respectively. These descriptions, together with the reported experimental configurations, are intended to support reproduction and independent verification of the results.

\bibliography{iclr2027_conference}
\bibliographystyle{iclr2027_conference}
\clearpage
\appendix
\begin{center}
    {\LARGE\bfseries Supplementary Material\par}
    \vspace{0.5em}
    % {\Large\bfseries
    % PanoDPG: Your Full Paper Title\par}
\end{center}

\vspace{1em}

{
\section{Empirical Analysis}
\label{app:empirical_analysis}

\paragraph{Experimental setup.}
We train one variable-resolution model per architecture:
PanoVGGT at seven ERP resolutions from 504$\times$252 to
1400$\times$700, and PanoDPG at eleven resolutions from
504$\times$252 to 2072$\times$1036. Both models use
PanoDPG's training data and five-frame inputs.
Each checkpoint is evaluated at every training resolution
on Holo360D and Stanford2D3D using five-frame inputs.
For PanoDPG, the cubemap face resolution remains fixed
at 686$\times$686, isolating the effect of ERP resolution.
These study-specific checkpoints are distinct from the
standard configurations in Tab.~\ref{tab:training_settings}.

\paragraph{Non-monotonic pose response.}
Tabs.~\ref{tab:panodpg_pose_correspondence_resolution}--%
\ref{tab:panovggt_stanford_resolution} reveal a consistent
overall pattern across the tested architectures and datasets:
pose accuracy initially improves with resolution but declines
with further increases. For PanoDPG on Holo360D, AUC@5 rises
from 0.7323 at 504$\times$252 to 0.8769 at 1120$\times$560,
then falls to 0.7190 at 2072$\times$1036.
On Stanford2D3D, the corresponding values are
0.7763, 0.9405, and 0.8099.
Importantly, this degradation occurs at resolutions
included during training and therefore cannot be
attributed solely to inference at unseen resolutions.

\paragraph{Implications for resolution allocation.}
Pose and geometry exhibit different resolution requirements.
As shown in Tab.~\ref{tab:panovggt_resolution}, for PanoVGGT on Holo360D, point-cloud F1 increases from
0.6232 to 0.7266 as resolution grows from 504$\times$252
to 1400$\times$700, whereas pose AUC@5 peaks at
1036$\times$518 and subsequently declines.
These findings identify an effective resolution range
for panoramic pose estimation: overly low resolutions
limit accuracy, while excessively high resolutions
can reduce it. They motivate our choice of
1036$\times$518 ERP inputs as a practical operating point
for pose estimation, while allocating higher-resolution
cubemap inputs to geometry reconstruction.

To further investigate the factors underlying the non-monotonic response of pose accuracy to input resolution, we examine visual conditions, image detail, and cross-view correspondence quality.

\paragraph{Visual conditions and image detail.}
As shown in Tab.~\ref{tab:resolution_scene_conditions}, we further examine PanoVGGT as resolution increases from
1036$\times$518 to 1400$\times$700.
AUC@5 improves by 0.18 percentage points in highly textured
scenes but decreases under low texture, repetitive patterns,
and low illumination, with the largest observed decrease
of 0.79 percentage points under low illumination.
This suggests that resolution sensitivity depends partly
on the availability of reliable visual cues.
In a separate image-detail experiment on Holo360D,
native 2072$\times$1036 images outperform images upsampled
from 1036$\times$518 to the same input size, as shown in Tab.~\ref{tab:resolution_image_detail}.
Thus, additional fine-scale detail remains beneficial
and does not by itself explain the high-resolution
pose degradation.

\paragraph{Cross-view correspondence quality.}
We evaluate attention-based cross-view correspondences
across resolutions using the same checkpoint and physical
query locations. As shown in Tab.~\ref{tab:panodpg_pose_correspondence_resolution}, on Holo360D, PanoDPG's mean correspondence
angular error decreases from 39.436$^\circ$ at
504$\times$252 to 37.802$^\circ$ at 1036$\times$518,
then increases to 40.383$^\circ$ at 2072$\times$1036.
Correspondence quality therefore exhibits a similar
overall non-monotonic response to pose accuracy,
linking high-resolution pose degradation to less
reliable cross-view matching.

\paragraph{Discussion.}
Together, these experiments suggest that reliable matching
requires sufficient clear and distinctive visual cues.
At low resolutions, insufficient image detail limits
the cues available for correspondence estimation.
Increasing resolution initially provides clearer cues,
improving matching and pose accuracy.
At excessively high resolutions, however, fixed-size
patches cover smaller angular regions and may capture
less distinctive geometric or semantic information,
making cross-view matching less reliable.
This provides a plausible explanation for the observed
non-monotonic response and empirical guidance for
resolution selection in panoramic reconstruction.

\begin{figure*}
    \centering
    \vspace{-10pt}
    \includegraphics[width=1.0\linewidth]{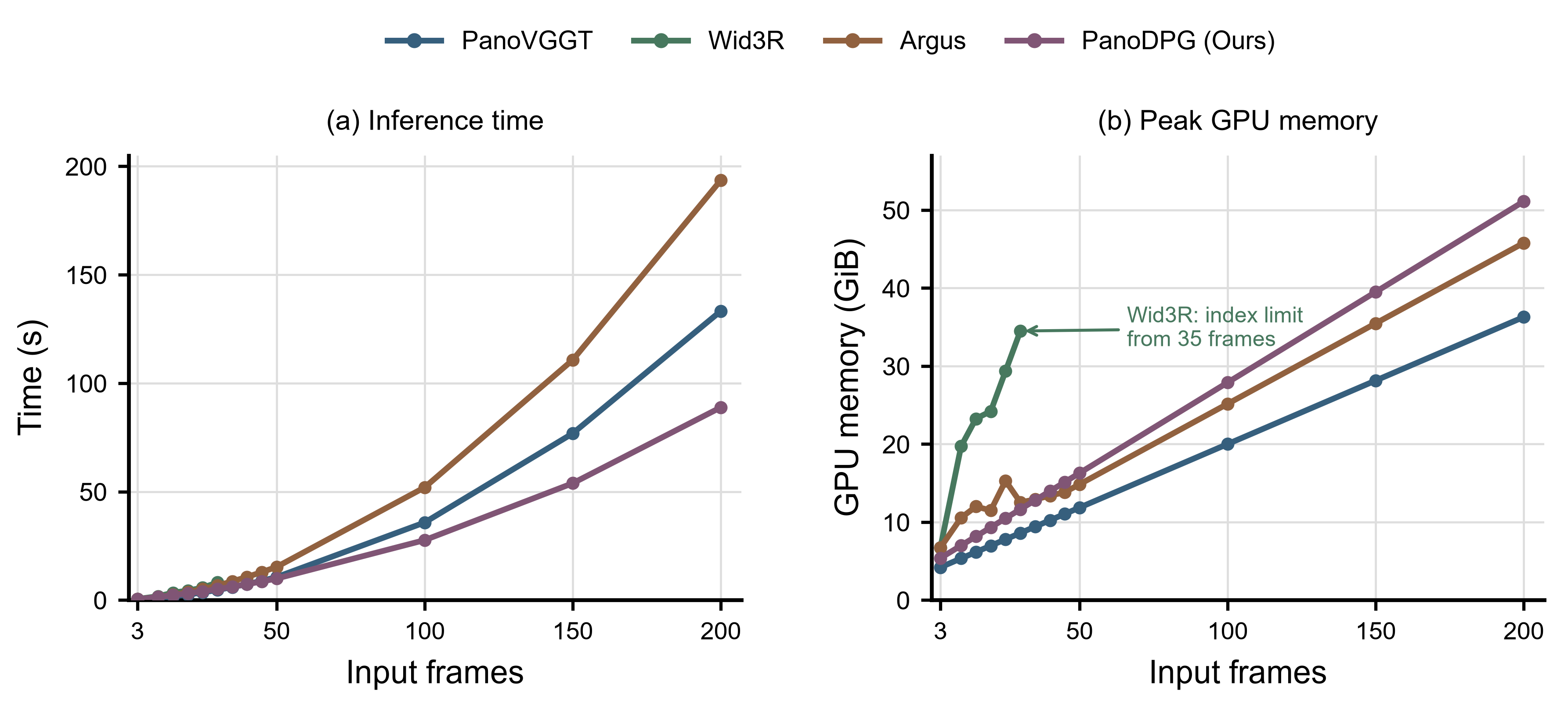}

    \caption{Inference efficiency with increasing input sequence length. We compare (a) inference time and (b) peak GPU memory across methods. PanoDPG achieves lower inference latency on long sequences, while Wid3R encounters an indexing limit at 35 frames.}

    \vspace{-5 pt}
    \label{fig:run_time_1k}
\end{figure*}

\section{Evaluation Metrics}
\label{app:evaluation_metrics}

\paragraph{Camera pose errors.}
Within each evaluation window, we consider all unordered
frame pairs $i<j$. Given predicted and ground-truth
camera-to-world poses $\hat{T}_i$ and $T_i$, their relative
transformations are
$\hat{T}_{ij}=\hat{T}_i^{-1}\hat{T}_j$ and
$T_{ij}=T_i^{-1}T_j$.
Pairs with ground-truth translation magnitude at most
$0.01$ in the ground-truth coordinate units are excluded.
The relative rotation matrices are projected onto
$\mathrm{SO}(3)$ using SVD before computing errors.

Let $\hat{R}_{ij}$, $R_{ij}$ and
$\hat{\mathbf{t}}_{ij}$, $\mathbf{t}_{ij}$ denote the
corresponding relative rotations and translations.
We compute rotation error and sign-invariant translation
direction error as
\begin{align}
e_R^{ij}
&=
\frac{180}{\pi}
\arccos\left(
\frac{
\operatorname{tr}(R_{ij}^{\top}\hat{R}_{ij})-1
}{2}
\right),
\\
e_T^{ij}
&=
\frac{180}{\pi}
\arccos\left(
\frac{
|\hat{\mathbf{t}}_{ij}^{\top}\mathbf{t}_{ij}|
}{
\|\hat{\mathbf{t}}_{ij}\|_2
\|\mathbf{t}_{ij}\|_2
}
\right).
\end{align}
The absolute inner product makes the translation
direction error invariant to sign.
Inverse-cosine inputs are clipped to their valid
numerical ranges. When the product of the translation
norms is at most $10^{-15}$, the translation direction
error is set to $90^\circ$.
Valid pairs are pooled across all evaluation windows
to compute the mean errors, denoted by
$R_{\mathrm{mean}}$ and $T_{\mathrm{mean}}$.
Both are reported in degrees.

\paragraph{Pose AUC.}
The joint pose error for each pair is
$e^{ij}=\max(e_R^{ij},e_T^{ij})$.
We compute AUC using a histogram-based approximation
with $1^\circ$ bins.
Let $M$ denote the total number of valid camera pairs
and $n_b$ the number of errors in the bin
$[b,b+1)$, with the final bin including its upper endpoint.
The normalized cumulative histogram is averaged as
\begin{equation}
\operatorname{AUC}@\tau
=
\frac{1}{M\tau}
\sum_{k=1}^{\tau}
\sum_{b=0}^{k-1} n_b,
\qquad \tau\in\{5,30\}.
\end{equation}
Errors exceeding $\tau$ remain in the normalization
denominator $M$. Higher AUC indicates better performance.

\paragraph{Point-cloud alignment.}
For each evaluation window, we estimate a single
similarity transformation comprising scale, rotation,
and translation, shared across all frames.
The transformation is fitted to corresponding predicted
and ground-truth points at pixels valid in both outputs,
sampled with a stride of two along both spatial dimensions.
After an initial least-squares fit, we perform three
refinement iterations. Each iteration reselects the
$90\%$ of sampled correspondences with the smallest
residuals and refits the transformation.
No ICP refinement is applied.
Sampling and residual trimming are used only for
alignment estimation; point-cloud metrics use all
valid evaluation points.

\paragraph{Point-cloud accuracy and completeness.}
Let $\mathcal{P}$ denote the aligned predicted point cloud
and $\mathcal{Q}$ the ground-truth point cloud.
Non-finite points are excluded.
Predicted points are retained only at locations valid
under both prediction and ground-truth masks, whereas
$\mathcal{Q}$ includes all ground-truth-valid points.

We compute directed nearest-neighbor distances with
a maximum distance of $d_{\max}=1.0$:
\begin{equation}
d_c(\mathbf{x},\mathcal{Y})
=
\min\left(
d_{\max},
\min_{\mathbf{y}\in\mathcal{Y}}
\|\mathbf{x}-\mathbf{y}\|_2
\right).
\end{equation}
Accuracy and completeness are then defined as
\begin{align}
\operatorname{Acc.}
&=
\frac{1}{|\mathcal{P}|}
\sum_{\mathbf{p}\in\mathcal{P}}
d_c(\mathbf{p},\mathcal{Q}),
\\
\operatorname{Comp.}
&=
\frac{1}{|\mathcal{Q}|}
\sum_{\mathbf{q}\in\mathcal{Q}}
d_c(\mathbf{q},\mathcal{P}).
\end{align}
Accuracy measures prediction-to-ground-truth distance,
while completeness measures ground-truth-to-prediction
distance. Distances retain the original ground-truth
coordinate units, and lower values are better.
Each metric is first computed independently for each
evaluation window and then averaged equally across windows.

\paragraph{Point-cloud F1.}
When reporting F1, precision and recall are the fractions
of prediction-to-ground-truth and ground-truth-to-prediction
nearest-neighbor distances strictly below $0.05$,
respectively. We compute their harmonic mean within each
window and then average the window-level F1 scores.
The threshold corresponds to $5$~cm when ground-truth
coordinates are expressed in meters.

\section{Additional evaluation}
\paragraph{Depth accuracy and boundary quality.}
Tab.~\ref{tab:depth_boundary_consistency} complements the pose and point-cloud evaluations with
depth accuracy, boundary quality, and cross-view depth consistency
on five datasets. PanoDPG (2K) achieves the lowest AbsRel and
highest boundary F1 on all five datasets, together with the
lowest boundary Chamfer error on four datasets. These results
demonstrate improved depth accuracy and sharper depth boundaries.
The best $\delta_1$ and cross-view consistency results vary across
methods and datasets.

\paragraph{Depth quality in polar regions.}
Tab.~\ref{tab:polar_depth} evaluates depth in the two ERP polar regions, where
equirectangular distortion is particularly pronounced. Both
PanoDPG configurations achieve lower AbsRel and RMSE than the
evaluated baselines on Holo360D, PanoCity, and Realsee3D. 

\paragraph{Original Argus checkpoint.}
Tab.\ref{tab:argus_pretrained_depth} separately reports depth, boundary, and consistency
results for the original Argus checkpoint using its official
560$\times$196 preprocessing, which crops the top and bottom
15\% of each panorama. This preserves its official input
configuration and distinguishes the cropped-input evaluation
from the full-panorama comparison in Tab.~\ref{tab:depth_boundary_consistency}.

% \paragraph{Inference efficiency at 1K resolution.}
% Figure~6 and Table~15 evaluate how inference time and peak GPU
% memory change with input sequence length at 1036$\times$518.
% PanoDPG additionally uses six 350$\times$350 cubemap faces per
% panorama. It becomes the fastest method from 40 frames onward
% among the tested sequence lengths. At 200 frames, it takes
% 88.856~s, reducing inference time by 33.3\% relative to PanoVGGT,
% while using more peak GPU memory (51.11 versus 36.29~GiB).
% Wid3R encounters an indexing error from 35 frames and runs out
% of memory at longer tested sequence lengths.

\paragraph{Consistency across cubemap faces.}
Tab.~\ref{tab:cubemap_overlap_consistency} examines agreement between predictions in overlapping
cubemap regions on Matterport3D. The mean relative depth and
3D discrepancies are 0.586\% and 0.662\%, respectively. For both
measures, 99.24\% of the evaluated samples have errors below
5\%. These results indicate close agreement between the
evaluated cubemap predictions.

\paragraph{Variability across training runs.}
Tab.~\ref{tab:retraining_stability} reports the mean and sample standard deviation over
three independent retraining runs of the 2K PanoDPG configuration,
using different random seeds and the same test samples.
The AUC@5 standard deviations range from 0.00035 to 0.00173
across the four datasets, quantifying the observed variation
across training runs.

\section{Visualization}
}
% Insert immediately after the Appendix C heading
% (version 11, page 15, printed line 799), before Figure 7.

\begin{figure}[!h]
    \centering
    \includegraphics[width=1.0\linewidth]{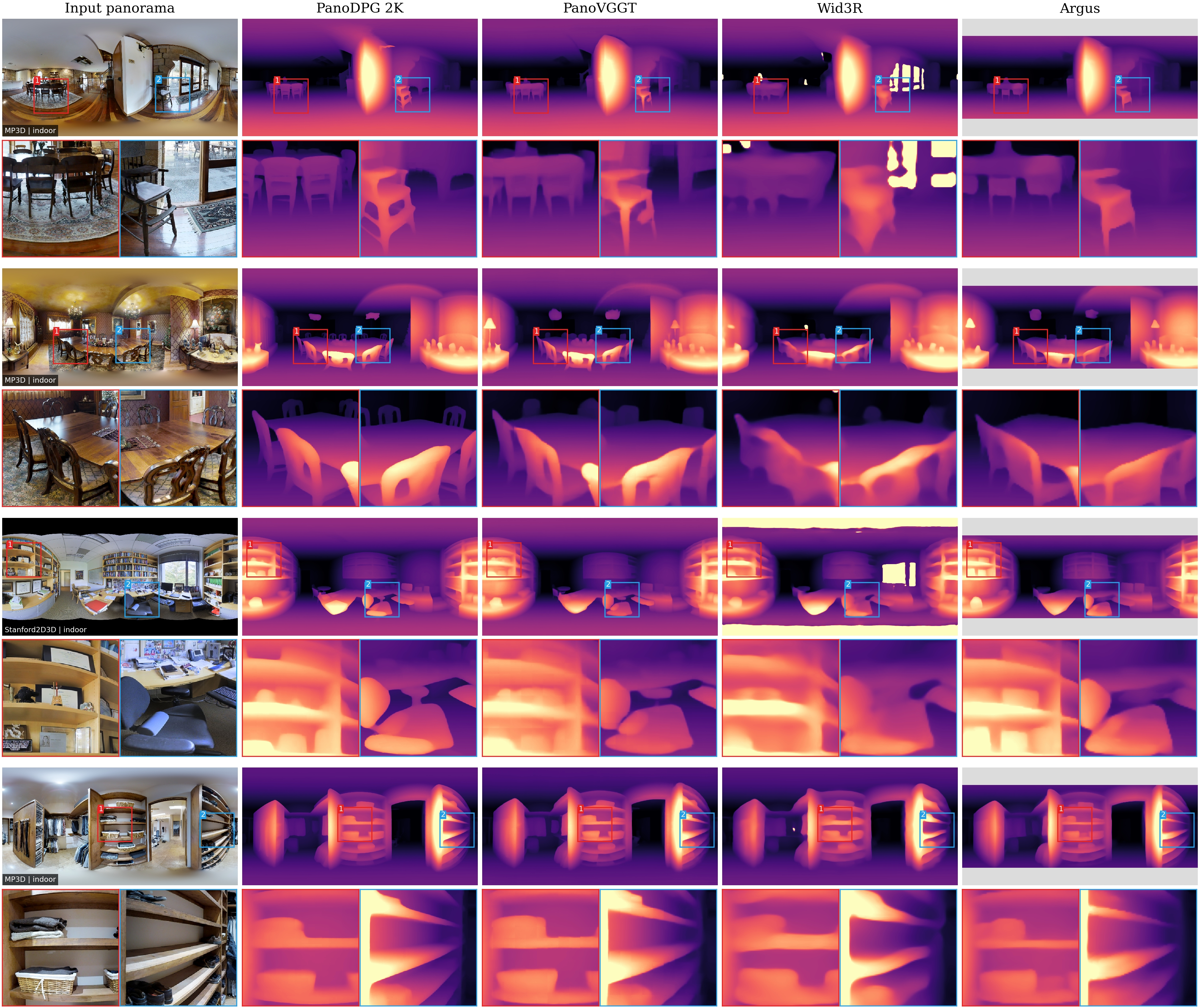}
    % \vspace{-15pt}
    \caption{Qualitative depth map comparison on indoor panoramic scenes. From left to right: input panorama, depth maps from PanoDPG (2K), PanoVGGT, Wid3R, and Argus. Zoomed crops highlight that our PanoDPG recovers sharper object boundaries}

    \vspace{0pt}
    \label{fig:depth}
\end{figure}

\begin{figure}[!h]
    \centering
    \includegraphics[width=1.0\linewidth]{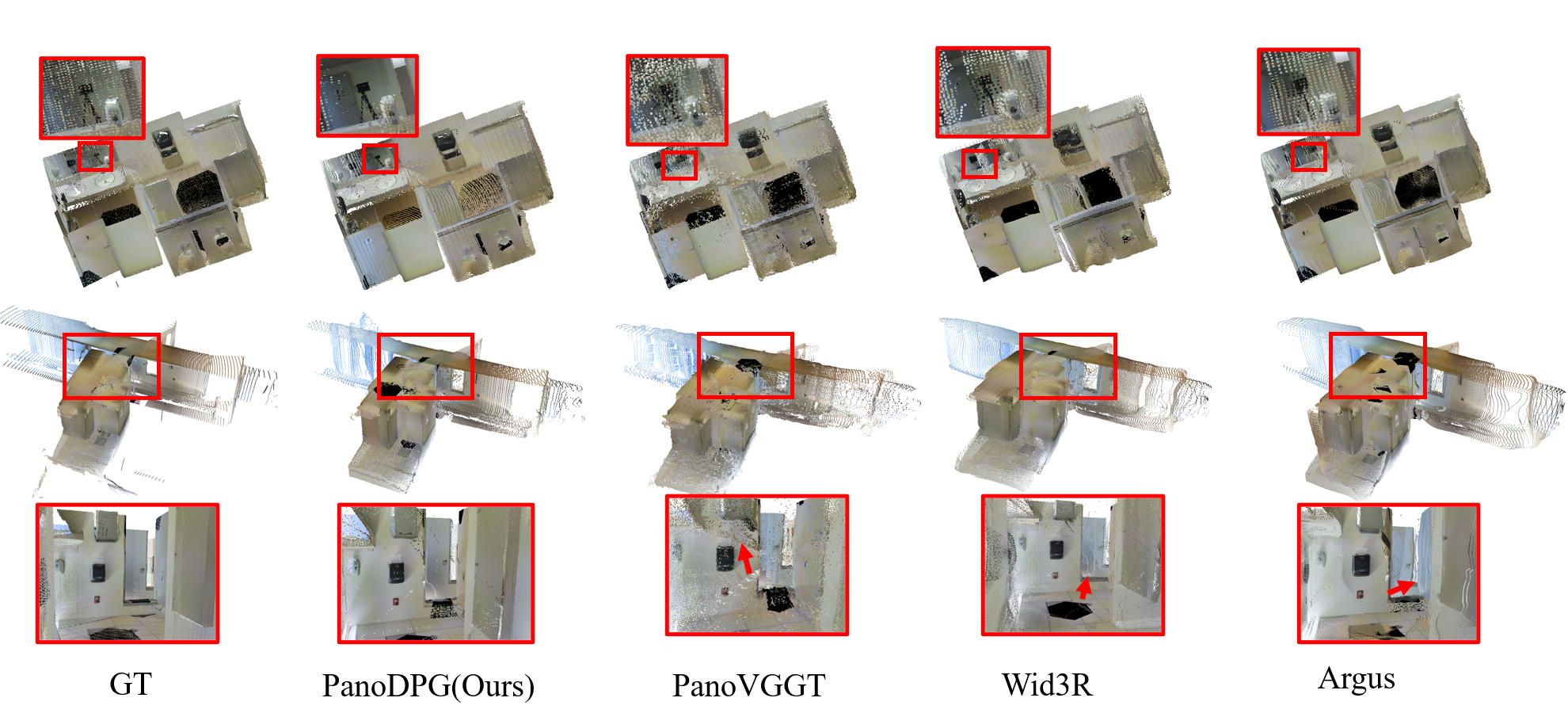}
    % \vspace{-15pt}
    \caption{Visualization example 1. }

    \vspace{0pt}
    \label{fig:visualization1}
\end{figure}

\begin{figure}[!h]
    \centering
    \includegraphics[width=1.0\linewidth]{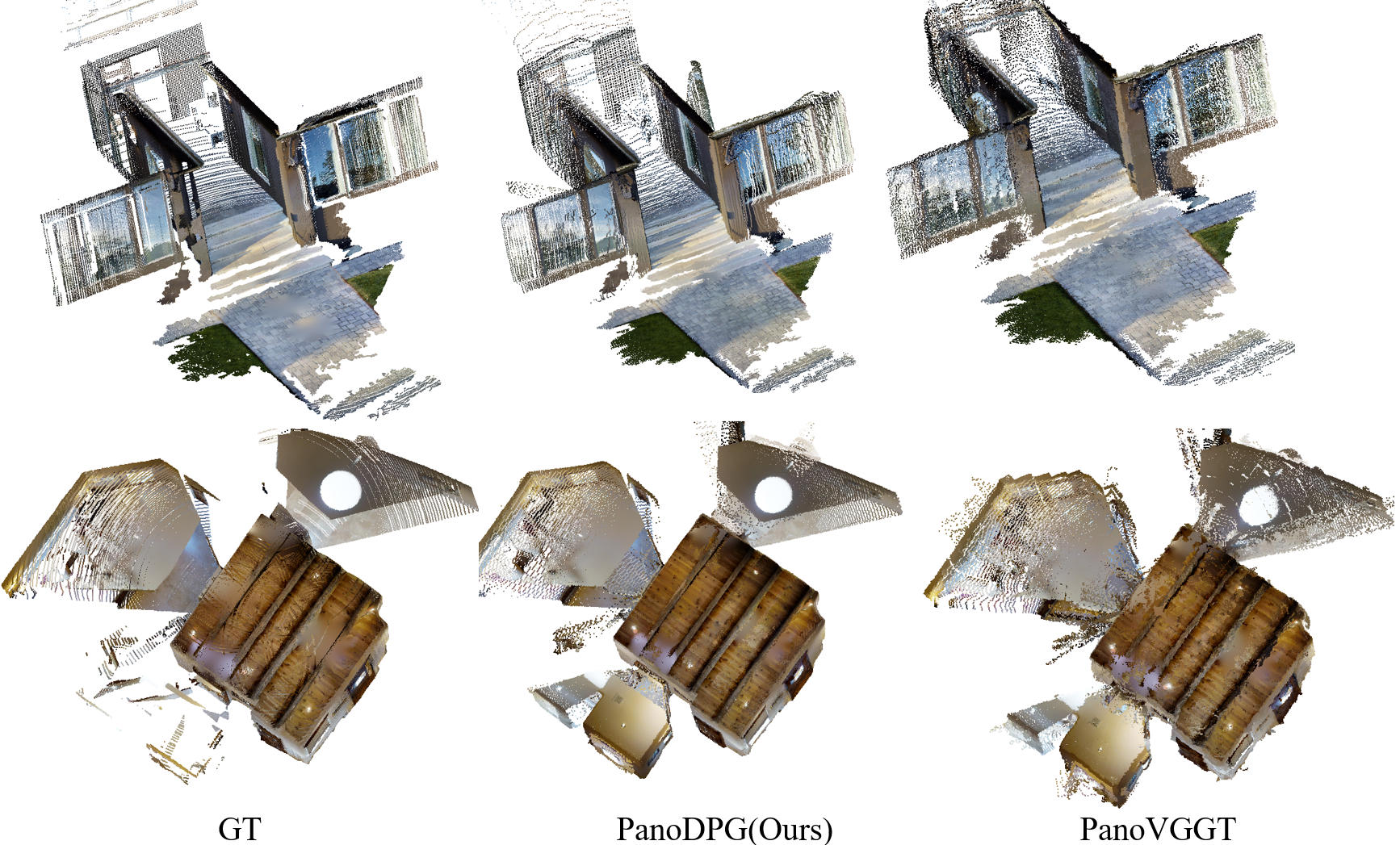}
    % \vspace{-15pt}
    \caption{Visualization example 2. }

    \vspace{0pt}
    \label{fig:visualization2}
\end{figure}

\begin{figure}[!h]
    \centering
    \includegraphics[width=1.0\linewidth]{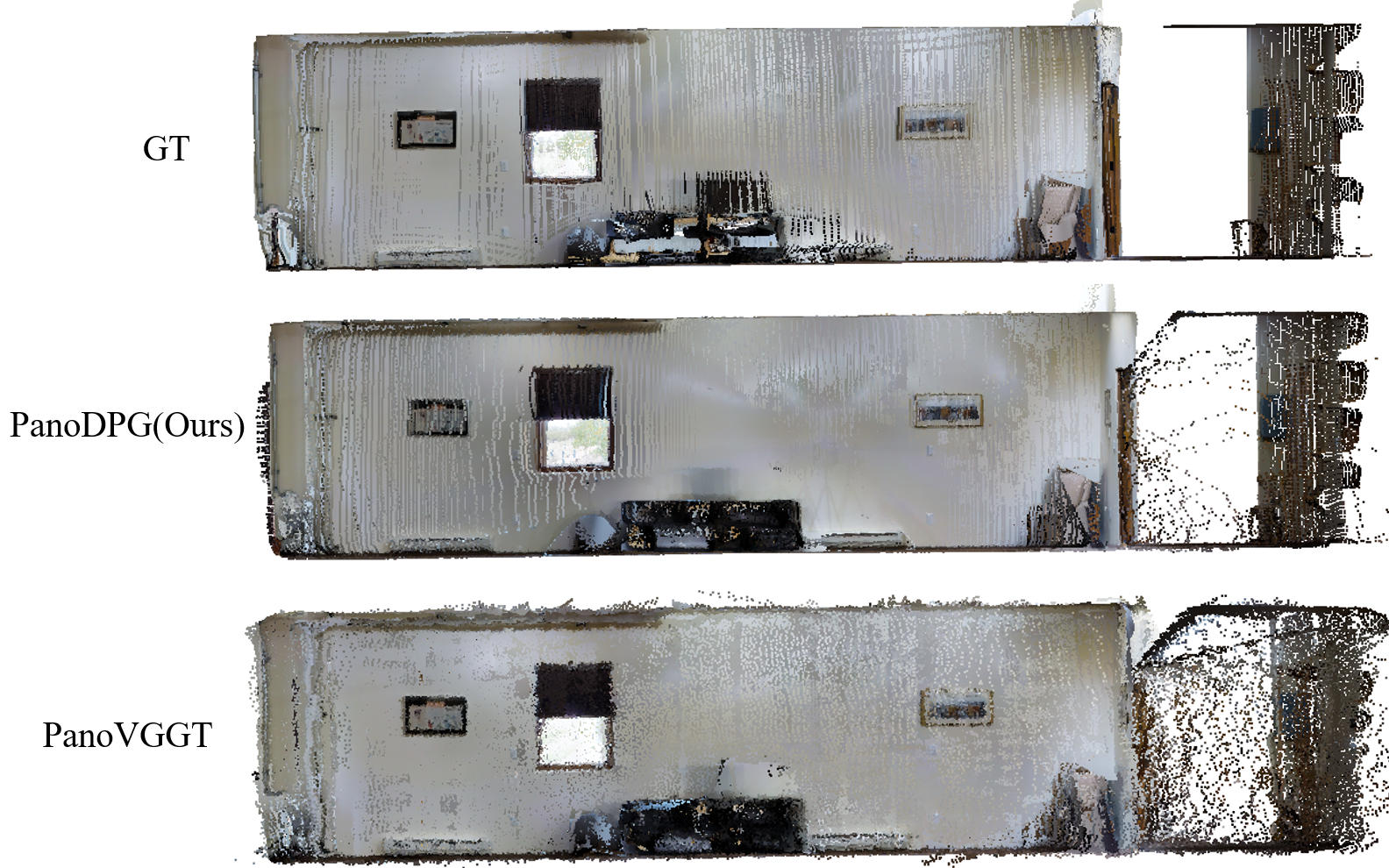}
    % \vspace{-15pt}
    \caption{Visualization example 3. }

    \vspace{0pt}
    \label{fig:visualization3}
\end{figure}

\begin{figure}[!h]
    \centering
    \includegraphics[width=0.7\linewidth]{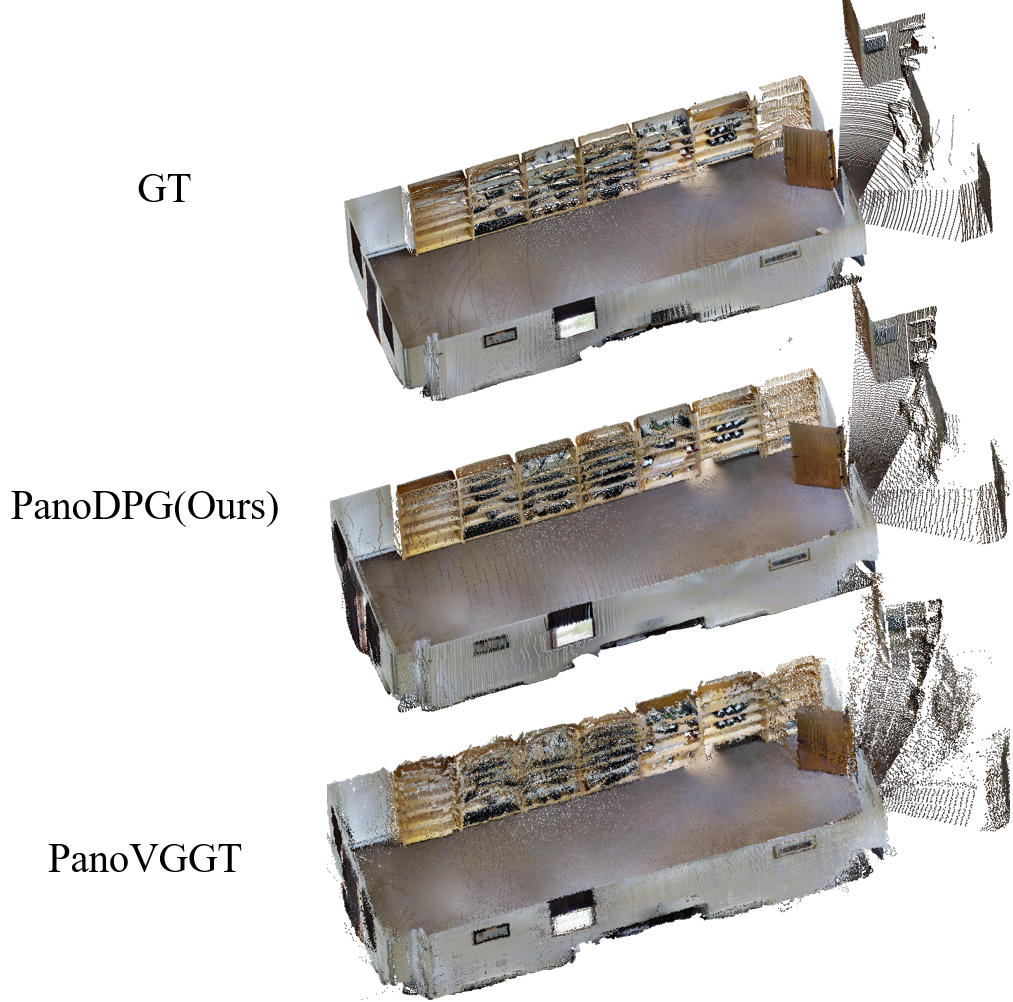}
    % \vspace{-15pt}
    \caption{Visualization example 4. }

    \vspace{0pt}
    \label{fig:visualization4}
\end{figure}

{
\paragraph{Depth-map details.}
Fig.~\ref{fig:depth} compares predicted depth maps and enlarged local
regions. PanoDPG (2K) preserves clearer structural details
and sharper object boundaries, including furniture structures
and shelf edges. These visual comparisons complement the
depth-accuracy and boundary-quality evaluations in Tab.~\ref{tab:depth_boundary_consistency}.

\paragraph{Point-cloud reconstruction.}
Fig.~\ref{fig:visualization1}--~\ref{fig:visualization4} present additional reconstruction examples
alongside ground truth. Fig~\ref{fig:visualization1} compares PanoDPG with PanoVGGT,
Wid3R, and Argus, with enlarged regions highlighting local
geometric quality. Fig.~\ref{fig:visualization2}--~\ref{fig:visualization4} provide further comparisons
with PanoVGGT across different scene layouts. These examples
show that PanoDPG preserves coherent scene structures and
fine local geometry, with fewer visible reconstruction
artifacts in the illustrated regions.
}

\section{Training configurations.}
Tab.~\ref{tab:training_settings} summarizes the training configurations of PanoDPG and
the fine-tuned baselines. All models use the same training
datasets, sampling ratios, ERP resolution, and frame-count
range. The table specifies the separately trained 1K and 2K
PanoDPG configurations, encoder initialization and training
status, optimizer settings, batch size, learning-rate schedule,
and training duration. The variable-resolution checkpoints used
in Tab.~\ref{tab:panodpg_pose_correspondence_resolution}--~\ref{tab:panovggt_stanford_resolution} follow the separate settings described above.

\begin{table*}[!ht]
\centering
\small
\setlength{\tabcolsep}{4pt}
\renewcommand{\arraystretch}{1.0}
\caption{Resolution sensitivity of PanoDPG on Holo360D.
We vary the ERP input resolution while fixing the cubemap
face resolution at 686$\times$686.
We report camera pose accuracy and global-attention correspondence
quality. All angular errors are measured in degrees.
Corr.$\leq 10^\circ$ denotes the proportion of correspondences
with angular error at most $10^\circ$.
Pink and orange indicate the best and second-best results
in each column, respectively. Tied results share the same rank.}
\label{tab:panodpg_pose_correspondence_resolution}

\resizebox{\textwidth}{!}{
\begin{tabular}{l|cccc|cc}
\toprule
& \multicolumn{4}{c|}{\textbf{Camera Pose}}
& \multicolumn{2}{c}{\textbf{Correspondence Quality}} \\
\cmidrule(lr){2-5}
\cmidrule(lr){6-7}

ERP Resolution
& AUC@5$\uparrow$
& AUC@30$\uparrow$
& $R_{\mathrm{mean}}$ ($^\circ$)$\downarrow$
& $T_{\mathrm{mean}}$ ($^\circ$)$\downarrow$
& Mean angular error ($^\circ$)$\downarrow$
& Corr.$\leq 10^\circ$ $\uparrow$ \\
\midrule

504$\times$252
& 0.7323
& 0.9411
& 1.3973
& 2.2131
& 39.436
& 21.63\% \\

700$\times$350
& 0.8048
& 0.9603
& 0.7284
& 1.5732
& 38.338
& \secondresult{23.02\%} \\

840$\times$420
& 0.8417
& 0.9679
& 0.6239
& 1.3899
& 38.130
& \secondresult{23.02\%} \\

1036$\times$518
& \secondresult{0.8765}
& \bestresult{0.9752}
& \secondresult{0.5209}
& \secondresult{1.1987}
& \bestresult{37.802}
& \bestresult{23.27\%} \\

1120$\times$560
& \bestresult{0.8769}
& \secondresult{0.9745}
& \bestresult{0.5110}
& \bestresult{1.1965}
& \secondresult{37.988}
& 22.93\% \\

1260$\times$630
& 0.8664
& 0.9724
& 0.5292
& 1.2627
& 38.246
& 22.38\% \\

1400$\times$700
& 0.8562
& 0.9673
& 0.9145
& 1.4449
& 38.495
& 21.77\% \\

1540$\times$770
& 0.8431
& 0.9670
& 0.9363
& 1.4010
& 39.045
& 20.99\% \\

1680$\times$840
& 0.8240
& 0.9627
& 0.9711
& 1.4972
& 39.273
& 20.39\% \\

1820$\times$910
& 0.7989
& 0.9565
& 1.0294
& 1.7047
& 39.584
& 19.78\% \\

2072$\times$1036
& 0.7190
& 0.9386
& 1.0294
& 2.2001
& 40.383
& 18.61\% \\

\bottomrule
\end{tabular}
}
\end{table*}

\begin{table*}[!ht]
\centering
\small
\setlength{\tabcolsep}{4pt}
\renewcommand{\arraystretch}{1.0}
\caption{Resolution sensitivity of PanoDPG on Stanford2D3D.
We vary the ERP input resolution while fixing the cubemap
face resolution at 686$\times$686.
We report pose accuracy and global-attention correspondence quality.
Correspondence error denotes the mean angular error;
Corr.$\leq10^\circ$ denotes the proportion of correspondences
with angular error at most $10^\circ$.
Pink and orange indicate the best and second-best
results in each column, respectively.}
\label{tab:pose_resolution}

\resizebox{\textwidth}{!}{
\begin{tabular}{l|cccc|cc}
\toprule
& \multicolumn{4}{c|}{\textbf{Camera Pose}}
& \multicolumn{2}{c}{\textbf{Correspondence Quality}} \\
\cmidrule(lr){2-5}
\cmidrule(lr){6-7}

ERP Resolution
& AUC@5$\uparrow$
& AUC@30$\uparrow$
& $R_{\mathrm{mean}}$ ($^\circ$)$\downarrow$
& $T_{\mathrm{mean}}$ ($^\circ$)$\downarrow$
& Mean angular error ($^\circ$)$\downarrow$
& Corr.$\leq10^\circ\uparrow$ \\
\midrule

504$\times$252
& 0.7763 & 0.9155
& 5.4477 & 2.9349
& 49.910 & 13.64\% \\

700$\times$350
& 0.8901 & 0.9639
& 1.0456 & 1.4171
& 49.228 & 14.59\% \\

840$\times$420
& 0.9084 & 0.9845
& 0.7077 & \secondresult{0.7614}
& 48.254 & 15.60\% \\

1036$\times$518
& 0.9252 & 0.9712
& 3.3015 & 0.8181
& 48.118 & \secondresult{15.76\%} \\

1120$\times$560
& \bestresult{0.9405}
& \bestresult{0.9861}
& \bestresult{0.6668}
& 0.8739
& \secondresult{47.701}
& 15.55\% \\

1260$\times$630
& \secondresult{0.9275}
& \secondresult{0.9859}
& \secondresult{0.6762}
& \bestresult{0.7355}
& \bestresult{47.673}
& \bestresult{15.90\%} \\

1400$\times$700
& 0.9092 & 0.9562
& 2.6093 & 1.6076
& 48.317 & 15.09\% \\

1540$\times$770
& 0.8992 & 0.9450
& 5.6807 & 1.6788
& 48.764 & 14.91\% \\

1680$\times$840
& 0.8977 & 0.9574
& 2.9510 & 1.2162
& 48.381 & 14.79\% \\

1820$\times$910
& 0.8794 & 0.9481
& 4.9199 & 1.5640
& 48.702 & 14.53\% \\

2072$\times$1036
& 0.8099 & 0.9347
& 4.6382 & 2.0767
& 49.516 & 14.03\% \\

\bottomrule
\end{tabular}
}
\end{table*}

\begin{table*}[!ht]
\centering
\small
\setlength{\tabcolsep}{4pt}
\renewcommand{\arraystretch}{1.0}
\caption{Resolution sensitivity of PanoVGGT on Holo360D.
We report point-cloud F1@5cm, camera pose accuracy,
and global-attention correspondence quality.
All angular errors are measured in degrees.
Corr.$\leq10^\circ$ denotes the proportion of correspondences
with angular error at most $10^\circ$.
Pink and orange indicate the best and second-best results
in each column, respectively. Tied results share the same rank.}
\label{tab:panovggt_resolution}

\resizebox{\textwidth}{!}{
\begin{tabular}{l|c|cccc|cc}
\toprule
& \multicolumn{1}{c|}{\textbf{Point Cloud}}
& \multicolumn{4}{c|}{\textbf{Camera Pose}}
& \multicolumn{2}{c}{\textbf{Correspondence Quality}} \\
\cmidrule(lr){2-2}
\cmidrule(lr){3-6}
\cmidrule(lr){7-8}

ERP Resolution
& F1@5cm$\uparrow$
& AUC@5$\uparrow$
& AUC@30$\uparrow$
& $R_{\mathrm{mean}}$ ($^\circ$)$\downarrow$
& $T_{\mathrm{mean}}$ ($^\circ$)$\downarrow$
& Mean angular error ($^\circ$)$\downarrow$
& Corr.$\leq10^\circ$ $\uparrow$ \\
\midrule

504$\times$252
& 0.6232
& 0.8756
& 0.9737
& 0.5448
& 1.2148
& 40.03
& 20.97\% \\

700$\times$350
& 0.6712
& 0.8929
& 0.9785
& 0.4838
& 1.0528
& 39.63
& 22.33\% \\

840$\times$420
& 0.6958
& 0.9051
& 0.9814
& 0.4585
& 0.9654
& 39.26
& 22.42\% \\

1036$\times$518
& 0.7223
& \bestresult{0.9102}
& \secondresult{0.9818}
& \bestresult{0.4354}
& \secondresult{0.9546}
& \secondresult{38.59}
& \bestresult{22.93\%} \\

1120$\times$560
& 0.7232
& \secondresult{0.9098}
& \bestresult{0.9820}
& \secondresult{0.4362}
& \bestresult{0.9388}
& 38.72
& \bestresult{22.93\%} \\

1260$\times$630
& \secondresult{0.7244}
& 0.9061
& 0.9816
& 0.4462
& 0.9621
& \bestresult{38.38}
& \secondresult{22.79\%} \\

1400$\times$700
& \bestresult{0.7266}
& 0.8995
& 0.9801
& 0.4567
& 0.9952
& 39.23
& 21.66\% \\

\bottomrule
\end{tabular}
}
\end{table*}

\begin{table*}[!ht]
\centering
\small
\setlength{\tabcolsep}{4pt}
\renewcommand{\arraystretch}{1.0}
\caption{Resolution sensitivity of PanoVGGT on Stanford2D3D.
We report point-cloud F1@5cm, camera pose accuracy, and
global-attention correspondence quality.
All angular errors are measured in degrees.
Corr.$\leq 10^\circ$ denotes the proportion of correspondences
with angular error at most $10^\circ$.
Pink and orange indicate the best and second-best results
in each column, respectively.}
\label{tab:panovggt_stanford_resolution}

\resizebox{\textwidth}{!}{
\begin{tabular}{l|c|cccc|cc}
\toprule
& \multicolumn{1}{c|}{\textbf{Point Cloud}}
& \multicolumn{4}{c|}{\textbf{Camera Pose}}
& \multicolumn{2}{c}{\textbf{Correspondence Quality}} \\
\cmidrule(lr){2-2}
\cmidrule(lr){3-6}
\cmidrule(lr){7-8}

ERP Resolution
& F1@5cm$\uparrow$
& AUC@5$\uparrow$
& AUC@30$\uparrow$
& $R_{\mathrm{mean}}$ ($^\circ$)$\downarrow$
& $T_{\mathrm{mean}}$ ($^\circ$)$\downarrow$
& Mean angular error ($^\circ$)$\downarrow$
& Corr.$\leq 10^\circ$ $\uparrow$ \\
\midrule

504$\times$252
& 0.8453
& 0.9750
& 0.9958
& 0.5603
& 0.4097
& 41.069
& 20.96\% \\

700$\times$350
& 0.8809
& 0.9888
& 0.9981
& 0.4687
& 0.3643
& 41.051
& 21.49\% \\

840$\times$420
& 0.8932
& 0.9931
& 0.9989
& 0.3994
& 0.3278
& 40.567
& 22.35\% \\

1036$\times$518
& 0.9038
& \bestresult{0.9966}
& \bestresult{0.9994}
& 0.3729
& \bestresult{0.3107}
& \secondresult{39.788}
& \secondresult{23.02\%} \\

1120$\times$560
& 0.9046
& \secondresult{0.9957}
& \secondresult{0.9993}
& \bestresult{0.3585}
& 0.3226
& \bestresult{39.621}
& \bestresult{23.09\%} \\

1260$\times$630
& \bestresult{0.9079}
& 0.9940
& 0.9990
& 0.3703
& 0.3193
& 40.034
& 22.41\% \\

1400$\times$700
& \secondresult{0.9067}
& 0.9931
& 0.9989
& \secondresult{0.3677}
& \secondresult{0.3185}
& 40.231
& 21.80\% \\

\bottomrule
\end{tabular}
}
\end{table*}

\providecommand{\bestresult}[1]{%
    \cellcolor[HTML]{FFCCC9}\textbf{#1}}
\providecommand{\secondresult}[1]{%
    \cellcolor[HTML]{FFCE93}#1}

\begin{table*}[!ht]
\centering
\small
\setlength{\tabcolsep}{3pt}
\renewcommand{\arraystretch}{1.0}
\caption{Quantitative comparison of depth accuracy, boundary quality,
and cross-view consistency. A superscript $\ast$ denotes a fine-tuned
baseline. PanoDPG is evaluated at 1K (1036$\times$518) and
2K (2072$\times$1036) resolutions.
Consistency error denotes the mean cross-view relative
depth error. All methods in this table are evaluated on full panoramas.
Results for the original Argus checkpoint are reported separately
in Table~\ref{tab:argus_pretrained_depth}
due to its vertically cropped inputs.}
\label{tab:depth_boundary_consistency}

\resizebox{\textwidth}{!}{
\begin{tabular}{ll|cc|cc|c}
\toprule
Dataset & Method
& AbsRel$\downarrow$
& $\delta_1\uparrow$
& Boundary F1$\uparrow$
& dbe\_chamfer$\downarrow$
& Consistency error$\downarrow$ \\
\midrule

Matterport3D & Argus$^\ast$
& 0.0423 & 97.29\%
& 0.0627
& 16.772
& \secondresult{3.82\%} \\

& Wid3R
& 0.0506 & 96.34\%
& 0.0253 & 45.744 & 7.16\% \\

& Wid3R$^\ast$
& 0.0420 & 97.38\%
& 0.0508 & 21.770 & 4.13\% \\

& PanoVGGT
& 0.0727 & 95.41\%
& 0.0337 & 18.495 & 6.47\% \\

& PanoVGGT$^\ast$
& \secondresult{0.0406}
& \bestresult{97.45\%}
& 0.0556 & 19.419
& \bestresult{3.75\%} \\

& \textbf{PanoDPG} (1K)
& 0.0413 & 97.29\%
& \secondresult{0.0629} & \secondresult{15.810} & 5.19\% \\

& \textbf{PanoDPG} (2K)
& \bestresult{0.0402}
& \secondresult{97.44\%}
& \bestresult{0.0773}
& \bestresult{14.543}
& 4.61\% \\
\midrule

Stanford2D3D & Argus$^\ast$
& 0.0407 & 97.22\%
& 0.0456
& 15.633 & 3.37\% \\

& Wid3R
& 0.1516 & 85.96\%
& 0.0187 & 32.833 & 6.44\% \\

& Wid3R$^\ast$
& 0.0352
& \secondresult{97.64\%}
& 0.0414 & 16.995 & 3.41\% \\

& PanoVGGT
& 0.0363 & 97.30\%
& 0.0450 & 15.881
& \secondresult{2.96\%} \\

& PanoVGGT$^\ast$
& 0.0352 & 97.62\%
& 0.0480 & 16.420
& \bestresult{2.88\%} \\

& \textbf{PanoDPG} (1K)
& \secondresult{0.0349}
& 97.63\%
& \secondresult{0.0520}
& \secondresult{13.932}
& 3.95\% \\

& \textbf{PanoDPG} (2K)
& \bestresult{0.0337}
& \bestresult{97.66\%}
& \bestresult{0.0628}
& \bestresult{12.997}
& 3.37\% \\
\midrule

PanoCity & Argus$^\ast$
& 0.0397 & 97.26\%
& 0.1067 & 2.977 & 1.97\% \\

& Wid3R
& 0.0681 & 94.73\%
& 0.0295 & 6.218 & 6.44\% \\

& Wid3R$^\ast$
& 0.0348 & 97.50\%
& 0.0937 & 3.485 & 2.06\% \\

& PanoVGGT
& \secondresult{0.0231}
& 97.84\%
& \secondresult{0.1130}
& \secondresult{2.782}
& \secondresult{1.19\%} \\

& PanoVGGT$^\ast$
& 0.0275 & 97.75\%
& 0.1116 & 2.978 & 1.43\% \\

& \textbf{PanoDPG} (1K)
& 0.0240
& \secondresult{97.92\%}
& 0.0954 & 2.988 & 2.12\% \\

& \textbf{PanoDPG} (2K)
& \bestresult{0.0191}
& \bestresult{98.31\%}
& \bestresult{0.2280}
& \bestresult{1.799}
& \bestresult{1.18\%} \\
\midrule

Holo360D & Argus$^\ast$
& 0.0481 & 97.11\%
& 0.0338 & 0.548
& \secondresult{2.34\%} \\

& Wid3R
& 0.1067 & 87.83\%
& 0.0100 & 36.846 & 5.63\% \\

& Wid3R$^\ast$
& 0.0495
& \secondresult{97.39\%}
& 0.0274 & 0.689 & 2.70\% \\

& PanoVGGT
& 0.1228 & 85.46\%
& 0.0190 & 4.989 & 8.77\% \\

& PanoVGGT$^\ast$
& \secondresult{0.0419}
& \bestresult{97.71\%}
& 0.0333 & 0.512
& \bestresult{2.23\%} \\

& \textbf{PanoDPG} (1K)
& 0.0431 & 97.19\%
& \secondresult{0.0544}
& \secondresult{0.453}
& 3.34\% \\

& \textbf{PanoDPG} (2K)
& \bestresult{0.0403}
& 97.37\%
& \bestresult{0.0677}
& \bestresult{0.429}
& 2.68\% \\
\midrule

Realsee3D & Argus$^\ast$
& 0.0387 & 98.25\%
& \secondresult{0.0981}
& \bestresult{18.517}
& \secondresult{2.72\%} \\

& Wid3R
& 0.0518 & 97.28\%
& 0.0321 & 45.304 & 7.57\% \\

& Wid3R$^\ast$
& 0.0462 & 97.85\%
& 0.0599 & 31.858 & 3.48\% \\

& PanoVGGT
& 0.0364
& \bestresult{98.34\%}
& 0.0813 & 25.366 & 3.73\% \\

& PanoVGGT$^\ast$
& 0.0414 & 98.16\%
& 0.0734 & 25.974 & 3.18\% \\

& \textbf{PanoDPG} (1K)
& \secondresult{0.0357}
& 98.18\%
& 0.0789 & 22.956 & 3.27\% \\

& \textbf{PanoDPG} (2K)
& \bestresult{0.0332}
& \secondresult{98.32\%}
& \bestresult{0.1068}
& \secondresult{20.015}
& \bestresult{2.65\%} \\

\bottomrule
\end{tabular}
}
\end{table*}

\begin{table}[!ht]
\centering
\scriptsize
\setlength{\tabcolsep}{3pt}
\renewcommand{\arraystretch}{1.05}
\caption{Depth accuracy in polar regions on Holo360D, PanoCity,
and Realsee3D, using ROI-based scale alignment.
A superscript $\ast$ denotes a fine-tuned baseline.
Pink and orange indicate the best and second-best results
within each dataset, respectively.}
\label{tab:polar_depth}

\begin{tabular}{ll|ccc}
\toprule
Dataset & Method
& AbsRel$\downarrow$
& RMSE$\downarrow$
& $\delta_1\uparrow$ \\
\midrule

Holo360D & Argus$^\ast$
& 0.0283 & 0.2463 & 98.21\% \\

& Wid3R$^\ast$
& 0.0311 & 0.2235 & 98.57\% \\

& PanoVGGT$^\ast$
& 0.0201 & 0.2015 & 98.89\% \\

& \textbf{PanoDPG} (1K)
& \secondresult{0.0147}
& \secondresult{0.1724}
& \secondresult{99.00\%} \\

& \textbf{PanoDPG} (2K)
& \bestresult{0.0133}
& \bestresult{0.1456}
& \bestresult{99.15\%} \\
\midrule

PanoCity & Argus$^\ast$
& 0.0074 & 0.0470 & 99.68\% \\

& Wid3R$^\ast$
& 0.0044 & 0.0480 & 99.74\% \\

& PanoVGGT$^\ast$
& 0.0035 & 0.0320 & 99.72\% \\

& \textbf{PanoDPG} (1K)
& \bestresult{0.0015}
& \bestresult{0.0272}
& \bestresult{99.87\%} \\

& \textbf{PanoDPG} (2K)
& \secondresult{0.0018}
& \secondresult{0.0305}
& \secondresult{99.86\%} \\
\midrule

Realsee3D & Argus$^\ast$
& 0.0201 & 0.0220 & 99.40\% \\

& Wid3R$^\ast$
& 0.0240 & 0.0270
& \secondresult{99.67\%} \\

& PanoVGGT$^\ast$
& 0.0146 & 0.0194
& \bestresult{99.70\%} \\

& \textbf{PanoDPG} (1K)
& \secondresult{0.0122}
& \secondresult{0.0172}
& 99.59\% \\

& \textbf{PanoDPG} (2K)
& \bestresult{0.0109}
& \bestresult{0.0160}
& 99.60\% \\

\bottomrule
\end{tabular}
\end{table}

\begin{table*}[!ht]
\centering
\small
\setlength{\tabcolsep}{4pt}
\renewcommand{\arraystretch}{1.0}
\caption{Depth accuracy, boundary quality, and cross-view consistency
of the original Argus checkpoint. Argus follows its official input
preprocessing (560 $\times$ 196), which crops the top and bottom 15\% of each panorama.
These results are reported separately from the full-panorama comparison
in Table~\ref{tab:depth_boundary_consistency}.}
\label{tab:argus_pretrained_depth}

\resizebox{\textwidth}{!}{
\begin{tabular}{l|cc|cc|c}
\toprule
Dataset
& AbsRel$\downarrow$
& $\delta_1\uparrow$
& Boundary F1$\uparrow$
& dbe\_chamfer$\downarrow$
& Consistency error$\downarrow$ \\
\midrule

Matterport3D
& 0.0830 & 94.02\%
& 0.0348 & 11.272 & 6.89\% \\

Stanford2D3D
& 0.0581 & 95.58\%
& 0.0339 & 7.921 & 5.34\% \\

PanoCity
& 0.1052 & 91.05\%
& 0.0302 & 4.821 & 6.98\% \\

Holo360D
& 0.5763 & 33.24\%
& 0.0016 & 6.044 & 53.65\% \\

Realsee3D
& 0.0187 & 98.85\%
& 0.0572 & 10.883 & 1.87\% \\

\bottomrule
\end{tabular}
}
\end{table*}

\begin{table*}[!ht]
\centering
\small
\setlength{\tabcolsep}{6pt}
\renewcommand{\arraystretch}{1.0}
\caption{Inference time and peak GPU memory with increasing input
sequence length. All methods use 1036$\times$518 ERP inputs;
PanoDPG additionally uses six 350$\times$350 cubemap faces
per panorama. Each cell reports forward-pass time (s) /
peak GPU memory (GiB). Bold indicates the fastest method
at each sequence length.}
\label{tab:latency_memory}

\resizebox{\textwidth}{!}{
\begin{tabular}{r|cccc}
\toprule
Input frames
& PanoVGGT
& Wid3R
& Argus
& \textbf{PanoDPG (Ours)} \\
\midrule

3
& \textbf{0.270} / 4.20
& 0.512 / 6.74
& 0.381 / 6.72
& 0.437 / 5.38 \\

10
& \textbf{0.990} / 5.35
& 1.783 / 19.74
& 1.431 / 10.56
& 1.412 / 7.00 \\

15
& \textbf{1.687} / 6.16
& 3.409 / 23.26
& 2.433 / 11.99
& 2.201 / 8.16 \\

20
& \textbf{2.531} / 6.97
& 4.385 / 24.21
& 3.659 / 11.49
& 3.067 / 9.32 \\

25
& \textbf{3.516} / 7.79
& 5.723 / 29.35
& 5.092 / 15.29
& 4.012 / 10.49 \\

30
& \textbf{4.668} / 8.60
& 8.123 / 34.49
& 6.738 / 12.53
& 5.040 / 11.64 \\

35
& \textbf{5.963} / 9.42
& Runtime error$^\dagger$
& 8.620 / 12.90
& 6.147 / 12.81 \\

40
& 7.394 / 10.23
& Runtime error$^\dagger$
& 10.674 / 13.39
& \textbf{7.325} / 13.97 \\

45
& 8.892 / 11.04
& Runtime error$^\dagger$
& 12.907 / 13.83
& \textbf{8.584} / 15.13 \\

50
& 10.594 / 11.86
& Runtime error$^\dagger$
& 15.296 / 14.85
& \textbf{9.929} / 16.29 \\

100
& 35.787 / 20.00
& Runtime error$^\dagger$
& 51.969 / 25.16
& \textbf{27.651} / 27.90 \\

150
& 76.861 / 28.15
& OOM
& 110.731 / 35.48
& \textbf{53.877} / 39.51 \\

200
& 133.269 / 36.29
& OOM
& 193.564 / 45.79
& \textbf{88.856} / 51.11 \\

\bottomrule
\end{tabular}
}

\vspace{2pt}
\begin{minipage}{\textwidth}
\footnotesize
$\dagger$: Wid3R's original implementation encounters a
32-bit indexing limit in the reflection-padding operator
of its radial-depth prediction head.
This runtime error is distinct from insufficient GPU memory.
OOM denotes an out-of-memory error.
\end{minipage}

\end{table*}

% Requires: booktabs, graphicx, array

% Requires: booktabs, graphicx, array

\begin{table*}[!ht]
\centering
\small
\setlength{\tabcolsep}{5pt}
\renewcommand{\arraystretch}{1.15}
\caption{Training configurations of PanoDPG and fine-tuned baselines.
All models use the same training datasets and dataset sampling ratios.}
\label{tab:training_settings}

\resizebox{\textwidth}{!}{
\begin{tabular}{
    >{\raggedright\arraybackslash}p{0.23\textwidth}|
    >{\raggedright\arraybackslash}p{0.40\textwidth}|
    >{\raggedright\arraybackslash}p{0.27\textwidth}
}
\toprule
\textbf{Setting}
& \textbf{PanoDPG}
& \textbf{Baselines} \\
\midrule

Model configurations
& 1K (six 350$\times$350 faces) /
  2K (six 686$\times$686 faces)
& PanoVGGT / Wid3R / Argus \\
\addlinespace[4pt]

Encoder initialization
& Pretrained $\pi^3$ weights
& Official pretrained weights of each model \\
\addlinespace[4pt]

Training datasets
& Holo360D, Matterport3D, PanoCity, Stanford2D3D
& Holo360D, Matterport3D, PanoCity, Stanford2D3D \\
\addlinespace[4pt]

Dataset sampling ratios
& 3:3:3:1
& 3:3:3:1 \\
\addlinespace[4pt]

Frames per sequence
& Variable, 2--10
& Variable, 2--10 \\
\addlinespace[4pt]

ERP training resolution
& 1036$\times$518
& 1036$\times$518 \\
\addlinespace[4pt]

Cubemap inputs
& \textbf{2K:} Six 686$\times$686 faces per frame,
  sampled from a 2072$\times$1036 ERP panorama.
  \newline
  \textbf{1K:} Six 350$\times$350 faces per frame,
  sampled from a 1036$\times$518 ERP panorama.
& No cubemap branch \\
\addlinespace[4pt]

Encoder training
& Shared between both branches; frozen
& Fine-tuned \\

\midrule

Optimizer
& AdamW
& AdamW \\
\addlinespace[4pt]

AdamW betas
& (0.9, 0.95)
& (0.9, 0.95) \\
\addlinespace[4pt]

Weight decay
& 0.05
& 0.05 \\
\addlinespace[4pt]

Mixed precision
& BF16
& BF16 \\
\addlinespace[4pt]

Gradient clipping norm
& 1.0
& 1.0 \\
\addlinespace[4pt]

\shortstack[l]{Gradient accumulation\\steps}
& 1
& 1 \\
\addlinespace[4pt]

\shortstack[l]{GPUs and global\\batch size}
& 4 GPUs, one sequence per GPU;
  global batch size of 4
& 4 GPUs, one sequence per GPU;
  global batch size of 4 \\
\addlinespace[4pt]

Learning-rate schedule
& Cosine annealing: $3\times10^{-5}\rightarrow3\times10^{-6}$
& Cosine annealing: $3\times10^{-5}\rightarrow3\times10^{-6}$ \\
\addlinespace[4pt]

Training iterations
& 20,000
& 20,000 \\

\bottomrule
\end{tabular}
}
\end{table*}

% Requires: booktabs, graphicx, and \usepackage[table]{xcolor}

\providecommand{\bestresult}[1]{%
    \cellcolor[HTML]{FFCCC9}\textbf{#1}}
\providecommand{\secondresult}[1]{%
    \cellcolor[HTML]{FFCE93}#1}

% Requires: booktabs and \usepackage[table]{xcolor}

\providecommand{\bestresult}[1]{%
    \cellcolor[HTML]{FFCCC9}\textbf{#1}}
\providecommand{\secondresult}[1]{%
    \cellcolor[HTML]{FFCE93}#1}

% Requires: booktabs

\begin{table}[!ht]
\centering
\small
\setlength{\tabcolsep}{4pt}
\renewcommand{\arraystretch}{1.1}
\caption{Consistency in overlapping cubemap regions on Matterport3D.}
\label{tab:cubemap_overlap_consistency}

\begin{tabular}{lcc}
\toprule
Metric
& \shortstack{Relative depth\\discrepancy}
& \shortstack{Relative 3D\\discrepancy} \\
\midrule

Mean error $\downarrow$
& 0.586\% & 0.662\% \\

Proportion with error $<1\%$ $\uparrow$
& 88.96\% & 88.41\% \\

Proportion with error $<2\%$ $\uparrow$
& 97.08\% & 97.04\% \\

Proportion with error $<5\%$ $\uparrow$
& 99.24\% & 99.24\% \\

\bottomrule
\end{tabular}
\end{table}

\begin{table*}[t]
\centering
\caption{Mean and sample standard deviation over three independent retraining runs of the 2K PanoDPG configuration. All runs use different random seeds and are evaluated on the same test samples using an identical protocol. Tables 1 and 2 retain the original single-run results.}
\label{tab:retraining_stability}
\small
\setlength{\tabcolsep}{4pt}
\renewcommand{\arraystretch}{1.1}
\resizebox{\textwidth}{!}{%
\begin{tabular}{l|cc|cccc}
\toprule
Dataset
& Acc.$\downarrow$
& Comp.$\downarrow$
& AUC@5$\uparrow$
& AUC@30$\uparrow$
& $R_{\mathrm{mean}}$ ($^\circ$)$\downarrow$
& $T_{\mathrm{mean}}$ ($^\circ$)$\downarrow$ \\
\midrule
Holo360D
& $0.09881 \pm 0.00198$
& $0.06764 \pm 0.00159$
& $0.90290 \pm 0.00173$
& $0.97996 \pm 0.00057$
& $0.38234 \pm 0.00239$
& $1.02415 \pm 0.02408$ \\

Matterport3D
& $0.03349 \pm 0.00022$
& $0.02232 \pm 0.00017$
& $0.96912 \pm 0.00149$
& $0.99485 \pm 0.00025$
& $0.46693 \pm 0.00824$
& $0.47994 \pm 0.00659$ \\

Stanford2D3D
& $0.03576 \pm 0.00047$
& $0.02946 \pm 0.00011$
& $0.97246 \pm 0.00078$
& $0.99448 \pm 0.00013$
& $0.43253 \pm 0.00430$
& $0.50818 \pm 0.00512$ \\

PanoCity
& $0.14252 \pm 0.00045$
& $0.13236 \pm 0.00033$
& $0.99222 \pm 0.00035$
& $0.99809 \pm 0.00006$
& $0.10660 \pm 0.00064$
& $0.25111 \pm 0.00213$ \\
\bottomrule
\end{tabular}%
}
\end{table*}

\begin{table}[H]
\centering
\small
\setlength{\tabcolsep}{6pt}
\renewcommand{\arraystretch}{1.1}
\caption{Effect of visual conditions on PanoVGGT's
resolution sensitivity. AUC@5 is reported at
1036$\times$518 and 1400$\times$700, respectively.
Changes are measured in percentage points (pp).}
\label{tab:resolution_scene_conditions}

\begin{tabular}{@{}lcc@{}}
\toprule
Condition
& AUC@5$\uparrow$
& Change (pp) \\
\midrule
High texture
& $0.9416 \rightarrow 0.9434$
& $+0.18$ \\

Low texture
& $0.9191 \rightarrow 0.9173$
& $-0.18$ \\

Repetitive patterns
& $0.9402 \rightarrow 0.9369$
& $-0.33$ \\

Low illumination
& $0.9093 \rightarrow 0.9014$
& $-0.79$ \\
\bottomrule
\end{tabular}
\end{table}

\begin{table}[H]
\centering
\small
\setlength{\tabcolsep}{6pt}
\renewcommand{\arraystretch}{1.1}
\caption{Effect of image detail on PanoDPG pose estimation
on Holo360D. We compare images upsampled from
1036$\times$518 to 2072$\times$1036 with native
2072$\times$1036 images using the same retrained
checkpoint. Each entry reports upsampled / native results.
AUC values are percentages; bold indicates the better
result within each pair.}
\label{tab:resolution_image_detail}

\begin{tabular}{@{}lcccc@{}}
\toprule
Method
& AUC@5 (\%)$\uparrow$
& AUC@30 (\%)$\uparrow$
& $R_{\mathrm{mean}}$ ($^\circ$)$\downarrow$
& $T_{\mathrm{mean}}$ ($^\circ$)$\downarrow$ \\
\midrule
PanoDPG
& 76.61 / \textbf{78.02}
& 94.07 / \textbf{94.81}
& 1.360 / \textbf{1.177}
& 1.974 / \textbf{1.759} \\
\bottomrule
\end{tabular}
\end{table}

% \section{Appendix}

\end{document}